\documentclass[10pt,twocolumn,letterpaper]{article}

\usepackage[pagenumbers]{cvpr} %

\usepackage{stfloats}      %

\definecolor{cvprblue}{rgb}{0.21,0.49,0.74}
\usepackage[pagebackref,breaklinks,colorlinks,allcolors=cvprblue]{hyperref}
\usepackage{url}            %
\usepackage{booktabs}       %
\usepackage{amsfonts}       %
\usepackage{nicefrac}       %
\usepackage{microtype}      %
\usepackage{xcolor}         %
\usepackage{amsmath}
\usepackage{graphicx}
\usepackage{comment}
\usepackage{pifont}
\usepackage{multirow}
\usepackage{adjustbox}
\usepackage{amssymb}
\usepackage{subcaption}
\usepackage{tabularx}
\usepackage[normalem]{ulem} 
\usepackage[table]{xcolor}
\usepackage[most]{tcolorbox}

\colorlet{cvprlightblue}{cvprblue!12}

\usepackage{tcolorbox}
\tcbuselibrary{breakable}

\newtcolorbox{highlightquestion}{
  breakable,
  colback=gray!10,
  colframe=black!40,
  boxrule=0.4pt,
  arc=2pt,
  left=6pt,
  right=6pt,
  top=4pt,
  bottom=4pt,
  fonttitle=\bfseries,
}

\newtcolorbox{researchquestionbox}{
    colback=cvprblue!5,
    colframe=cvprblue,
    boxrule=0.7pt,
    arc=2pt,
    left=7pt,
    right=7pt,
    top=6pt,
    bottom=6pt,
    before skip=7pt,
    after skip=7pt
}

\newcommand{\researchquestion}[1]{%
    \begin{researchquestionbox}
        \noindent\textcolor{cvprblue}{\emph{#1}}
    \end{researchquestionbox}
}

\def\confName{CVPR}
\def\confYear{2027}

\title{Benchmarking Multimodal-Language Models for \\Autonomous Driving in Real-World Conditions}

\author{Daniel Feijoo~$^{1,2\dagger}$, Paula Garrido-Mellado~$^{1,2}$, Marcelo Sánchez~$^{3}$, Álvaro García~$^{1}$, Marcos V. Conde~$^{1\dagger}$ \\
{\small $^1$~Cidaut AI, Valladolid, Spain} {\small $^2$~Department of Computer Science, Universidad de Valladolid, Spain}  {\small $^3$~ NVIDIA, Barcelona, Spain}\\
{\small$\dagger$ Corresponding Authors \{danfei,marcos.conde\}@cidaut.es}
}

\begin{document}
\twocolumn[{%
\renewcommand\twocolumn[1][]{#1}%
\maketitle
\begin{center}
    \centering
    \resizebox{\linewidth}{!}{%
        \includegraphics[height=5cm]{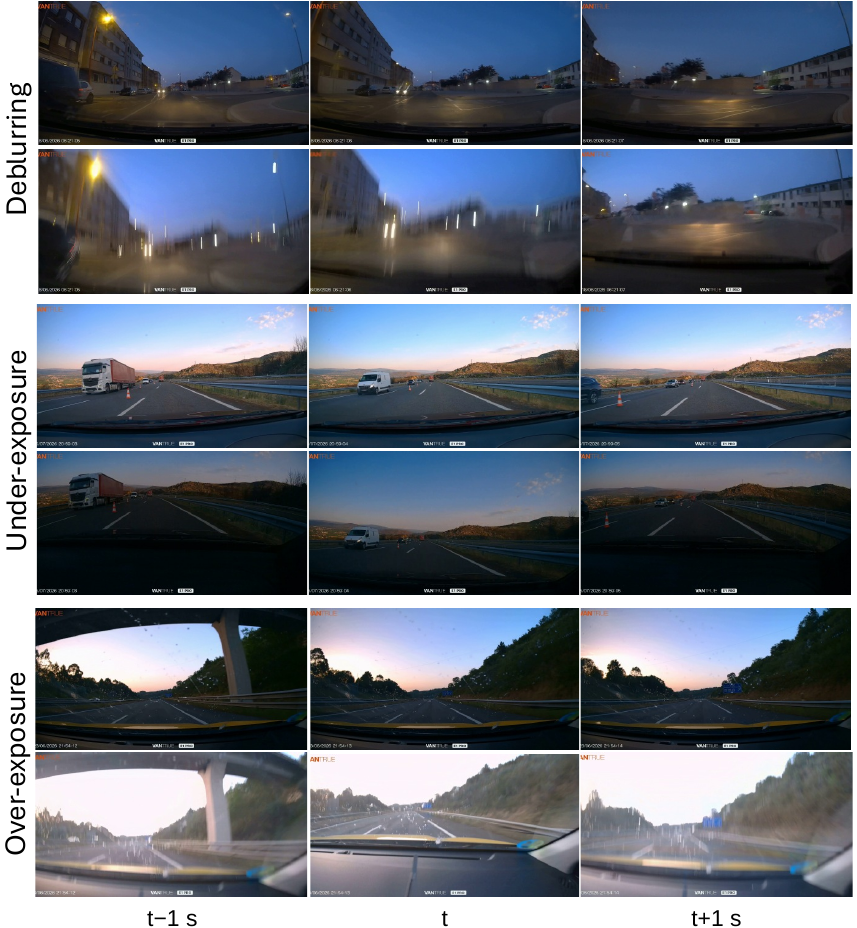}%
        \hspace{2mm}%
        \includegraphics[height=5cm]{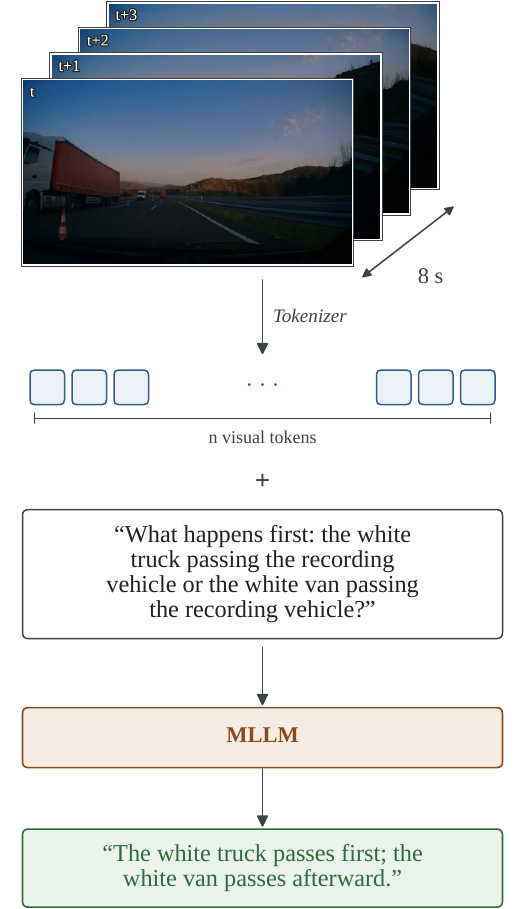}%
        \hspace{2mm}%
        \includegraphics[height=5cm]{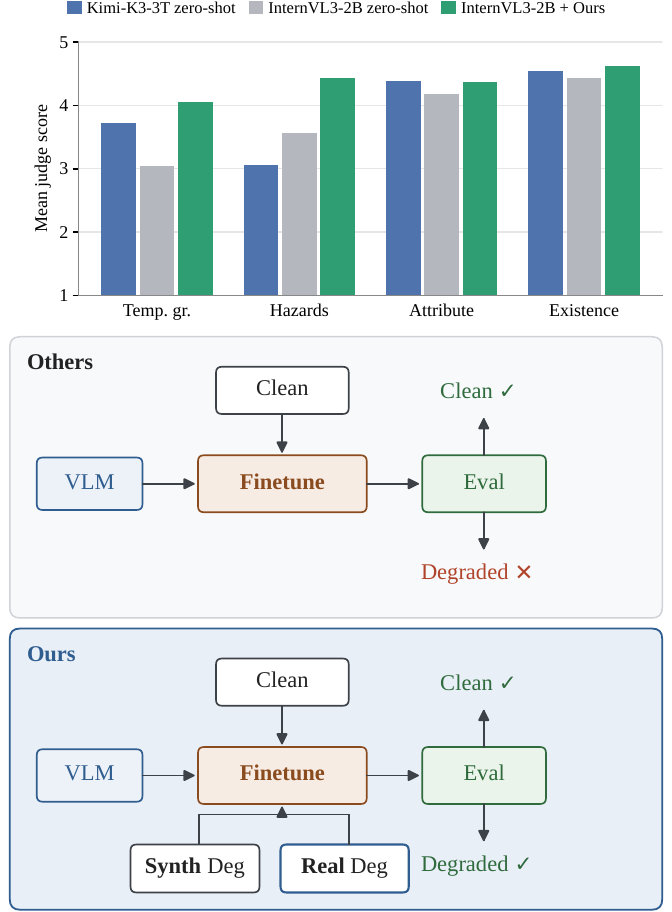}%
    }
   \captionof{figure}{\textbf{Our MEIGA Dataset and Benchmark.} Left: paired clips from our dataset, with the clean camera on top and the degraded camera below, recorded simultaneously, for the three real degradations: motion blur, under-exposure, and over-exposure. Middle: the frames of a clip and a question are fed to a multimodal LLM, which answers in natural language. Right, top: mean judge score on degraded clips of Kimi-K3-3T, zero-shot InternVL3-2B, and InternVL3-2B finetuned on our data, which closes the gap between large and small VLMs. Right, bottom: our training approach compared with previous works.}
    \label{fig:teaser}
\end{center}
}]

\begin{abstract}
 Cameras are a primary perception source in autonomous driving (AD), yet their physical limitations can produce degraded images that compromise the robustness of downstream decision-making and planning. This paper studies the robustness of Vision-Language Models (VLMs) to realistic camera degradations in AD. To this end, we propose a novel data collection methodology based on a synchronized double-rig camera system that records the same scene simultaneously with a clean and a degraded camera, the latter subject to controlled vibration and exposure changes. With this system, we gather 4481 pairs of clean and degraded driving clips, labelled by large-capacity VLMs through a pipeline aligned with human annotation, which constitute our \textbf{MEIGA} dataset, covering 10 driving tasks ranging from object existence to hazard detection. Using MEIGA, we benchmark 16 VLMs, from small models to large-capacity ones, and show that all of them degrade on corrupted inputs. Finally, we show that small VLMs finetuned on MEIGA match or surpass large VLMs, and that training on a mixture of clean, synthetic and real degraded data yields the best results on degraded clips. Code and dataset at \url{https://cidautai.github.io/MEIGA}.
\end{abstract}

\section{Introduction}
\label{sec:intro}

\researchquestion{How robust are multimodal language models
for autonomous driving tasks in adverse conditions?}

Multimodal Large Language Models (MLLMs) have emerged as promising tools for autonomous driving (AD), enabling scene understanding, temporal reasoning, and interpretable decision-making. As this work focuses on their visual input, we refer to them as Vision-Language Models (VLMs) for simplicity. However, their reliability depends on visual observations that are rarely ideal. Camera vibrations, motion blur, underexposure, and overexposure can obscure critical visual information, potentially compromising driving perception and reasoning. Despite these challenges are well-known, existing robustness evaluations largely rely on simulations or synthetic degradations applied to clean imagery and videos~\cite{xie2025vlmsdrivebench, tang2026robustr1, priyadershi2026lost}. The lack of synchronized clean and physically degraded video data makes it difficult to isolate the impact of camera degradations on driving-related reasoning.

To address this gap, we introduce the \textbf{M}ulti-condition \textbf{E}valuation of \textbf{I}mage de\textbf{G}raded \textbf{A}utonomous-driving (\textbf{MEIGA}), a novel real-world dataset and benchmark for evaluating VLM robustness in AD. Unlike previous approaches, we employ a synchronized dual-camera system to capture clean and physically degraded videos of the same driving scenarios. Our dataset comprises \textbf{4481 paired video clips} collected during 10.3 hours of real-world driving, covering different roads, lighting conditions, and vehicle speeds. %
The annotations are generated using a human-calibrated VLM labelling pipeline, and we evaluate on ten driving tasks spanning perception, temporal understanding, and driving reasoning. %

Using MEIGA, we benchmark \textbf{16 VLMs}, ranging from compact 2B-parameter models to frontier models with trillions of parameters. Our experiments reveal that real camera degradations reduce performance across all evaluated models. However, it showcases the surprising robustness properties of large models. More importantly, we demonstrate that \emph{small VLMs can match or surpass much larger models} through targeted finetuning using our data. %

\textcolor{cvprblue}{\bf In summary, our main contributions are threefold}:

\begin{itemize}
    \item \textbf{Real-world dataset.} We introduce MEIGA, a dataset of 4481 synchronized clean and physically degraded driving video pairs, together with their synthetic counterparts, with annotations covering ten driving tasks.
    
    \item \textbf{Robustness benchmark.} We establish a systematic evaluation of 16 models under real camera degradations, supported by human-calibrated annotations and evaluation metrics. See the framework in Figure~\ref{fig:teaser} (middle).
    
    \item \textbf{Efficient model adaptation.} We demonstrate that small VLMs of 2--4B parameters, finetuned using our dataset and a mixture of real and synthetic degradations, can match or surpass models with hundreds of billions or trillions of parameters. See the results in Figure~\ref{fig:teaser} (right).
\end{itemize}

\section{Related Works}
\label{sec:related}

\subsection{VLMs for Autonomous Driving}
Current autonomous driving (AD) architectures are end-to-end foundation models such as UniAD~\cite{hu2023planninguniad}, which jointly optimize tasks but lack explicit reasoning and struggle in long-tail scenarios~\cite{chen2024endsurvey}. Vision-Language Models (VLMs) address these limitations by pairing large-scale world knowledge with explicit chain-of-thought reasoning, initially framing driving as single-frame visual question answering~\cite{sima2024drivelm} before expanding to multi-frame video understanding and Vision-Language-Action models (VLAs)~\cite{Jiang2025surveyVLA,zhou2026opendrivevla,renz2025simlingo,wang2025alpamayo} that map visual reasoning directly to trajectories and control signals~\cite{guo2024vlmauto,xing2025openemma,xu2024drivegpt4}. However, deploying these capabilities in real vehicles exposes critical limitations. First, while frontier general-purpose VLMs now scale to hundreds of billions or trillions of parameters~\cite{qwen35,xu2026deepseek,team2026kimi} and most driving VLMs rely on backbones of 7B parameters or more, strict onboard latency and hardware constraints prohibit running such models in real time. This has spurred a wave of compact, edge-oriented models ($\le$4B parameters), including the 2B variant of Cosmos-Reason2~\cite{nvidia2025cosmosreason2} (which underpins Alpamayo-R1) and driving-specific backbones like Qwen-Drive~\cite{zhou2026qwendrive}. Second, regardless of parameter count, existing driving VLMs are overwhelmingly trained and benchmarked on curated, clean imagery. Because language reasoning serves as the intermediate representation for downstream planning, visual degradations risk corrupting the model's reasoning chain, yet this remains largely unexplored in academia.

\subsection{Robustness of VLMs}
\label{sec:robustness_vlm}

In real-world driving environments, camera sensors frequently suffer from visual degradations caused by glare, poor lighting, and harsh weather.
This led to the development of specialized benchmarks like ACDC \cite{sakaridis2021acdc}, which provides paired images of identical locations under both adverse and clear conditions.
These environmental artifacts heavily penalize standard perception tasks, causing notable failures in areas like semantic segmentation when exposed to severe glare \cite{huang2022analysisexposure}.
Mitigation strategies have remained task-specific, either learning restoration jointly with the downstream task, as in simultaneous dehazing and depth estimation~\cite{wei2024enforcinghaze}, or enhancing images before processing, such as Zero-DCE++~\cite{li2021learningzerodce} for low-light lane detection~\cite{liu2024lane} and RetinexFormer~\cite{cai2023retinexformer} for low-light Simultaneous Localization and Mapping (SLAM)~\cite{jiang2025researchslam}.

Robustness studies have since extended to VLMs, mostly in general domains and on single images. Their performance drops under compression artifacts from Versatile Video Coding (VVC)~\cite{bross2021developmentsvvc} at increasing quantization parameters~\cite{fang2024accurate}, under varying input resolution~\cite{li2026resbench}, and when COCO~\cite{lin2014microsoftcoco} images are mixed with other images or random patches~\cite{park2024rococo}. Other works also address mitigation~\cite{pathak2025lrfm}, for instance %
Robust-R1~\cite{tang2026robustr1} trains degradation-aware reasoning on synthetically degraded images featuring blur, lens distortions, and poor lighting. In driving, DriveBench~\cite{xie2025vlmsdrivebench} evaluates VLMs on single-frame nuScenes images under 15 synthetic corruptions, finding that their answers often rely on prior knowledge or textual cues rather than visual evidence. Applying synthetic noise, brightness shifts, and fog to the multi-frame input of Alpamayo-R1~\cite{wang2025alpamayo} reveals that changes in its reasoning coincide with a roughly 5$\times$ increase in trajectory deviation, while off-the-shelf preprocessing defenses provide only marginal relief~\cite{priyadershi2026lost}.

However, these studies rely on synthetic degradations, mostly on single images, while real adverse-condition datasets such as ACDC~\cite{sakaridis2021acdc} capture weather rather than camera degradations in unsynchronized still images. MEIGA instead provides synchronized clean and degraded video clips with real exposure and motion-blur degradations, along with synthetic counterparts sharing the same parameters.

\section{Methodology}
\label{sec:method}

\subsection{Dataset Collection}
\begin{figure*}[t]
    \centering
    \includegraphics[width=\linewidth]{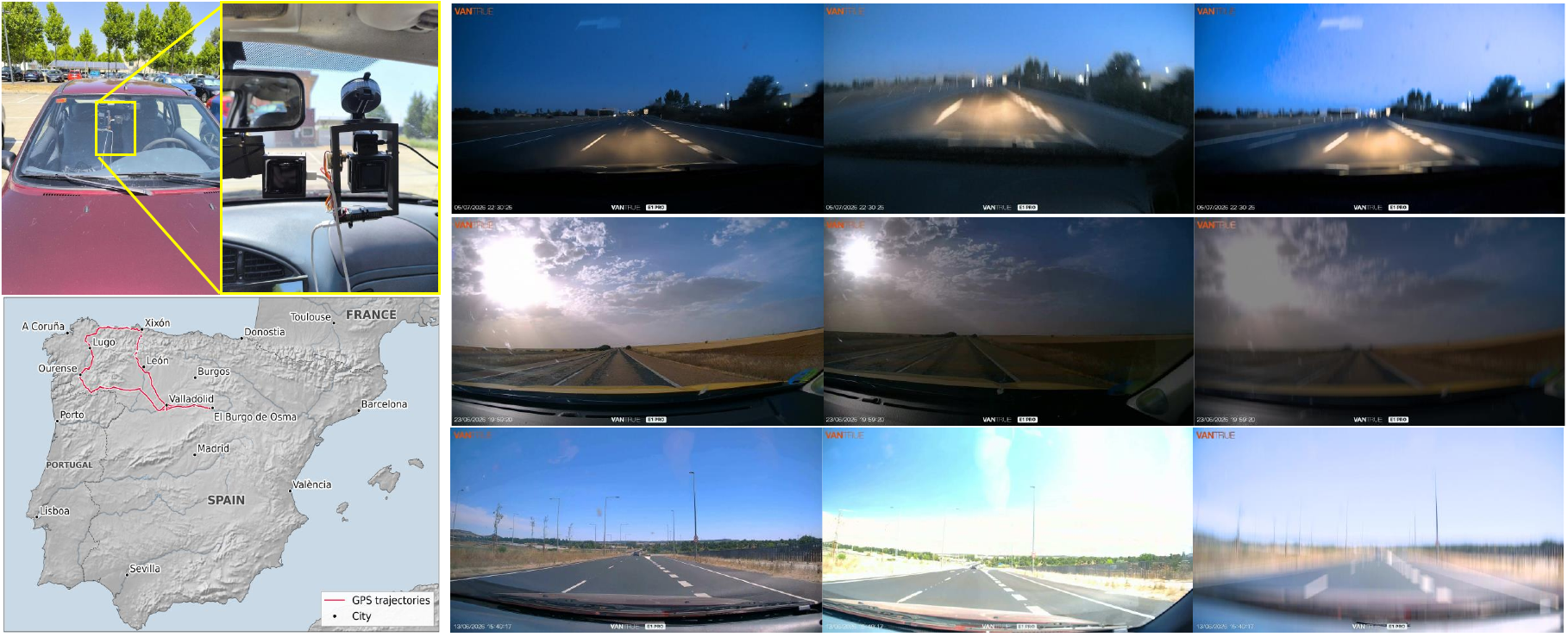}
    \caption{\textbf{Experimental setup and qualitative samples.} Left: double-rig camera system recording the front view of the driving journeys, with the recorded routes shown below it. Right: examples of clean, real degraded, and synthetic degraded frames from MEIGA, in that order.}
    \label{fig:exp-setup}
\end{figure*}

To study how VLMs respond to camera degradations, we build the MEIGA dataset with a double-rig camera system that records the same scene simultaneously from a clean reference camera and a degraded camera, mounted on physically separated rigs to the windshield, so that the oscillation of the degraded camera does not propagate to the clean one. Since both views share the same content, the degradation is the only difference between them, and the labels obtained on the clean clips can be transferred to their degraded counterparts. The system (\Cref{fig:exp-setup}) comprises two VanTrue E1 Pro dashcams, a GPS receiver, and an ESP32 microcontroller driving a servomotor that oscillates the degraded camera. Both cameras record 1-minute videos. For each video, the exposure value (EV) of the degraded camera, and the servo amplitude (the angular extent of each servo sweep, in degrees) and delay (the interval between consecutive servo movements, in milliseconds) are randomly set, with amplitude and delay sampled uniformly and kept fixed. This produces the \textbf{two degradations} present in our real degraded clips: exposure shifts and motion blur. 

We choose exposure shifts, which are known to harm downstream perception~\cite{huang2022analysisexposure}, and vertical oscillation, which emulates a loosely mounted camera, because they can be physically induced on one camera only. We exclude sensor noise, which could only be added synthetically, as in prior work~\cite{xie2025vlmsdrivebench}, and weather, which affects both cameras alike. A Raspberry Pi 3 keeps both videos aligned within $\sim$0.3\,s and logs the GPS position, ego speed, and sampled settings, which later determine the clip length and difficulty (\cref{sec:data-prep}) and the parameters of the synthetic counterparts (\cref{subsec:synthetic}).

The dataset is collected on journeys across northwestern Spain (\cref{fig:exp-setup}), through cities such as Valladolid and towns such as Sobrado do Bispo, along both highways and regional roads. The 10.3 hours of footage yield 4481 clips of 5--11\,s, whose length depends on the ego speed (\cref{sec:data-prep}), with 3558 used for training and 923 for testing. The split is randomized at the level of the 1-minute videos, so that all clips from the same video belong to the same split, limiting the overlap between training and test data.
 
\subsection{Dataset preparation}
\label{sec:data-prep}
Before splitting the videos into clips, we anonymize them by segmenting license plates and faces with SAM3~\cite{carion2026sam} and applying Gaussian blur to the resulting masks. Clip length is then adapted to ego speed, grouped into slow (0--22\,km/h), medium (22--58\,km/h), fast (58--95\,km/h), and highway (95--120\,km/h). Highway scenes evolve slowly, so their clips span 9--11\,s to capture relevant events, whereas medium and fast clips, typical of urban areas and secondary roads with denser events, span 7--9\,s. Slow clips, often recorded in traffic, at red lights, or at pedestrian crossings, span 5--7\,s; the ego vehicle moves during at least half of each clip, and clips where it remains stopped are discarded. Within each group, clip lengths are sampled at random, and consecutive clips overlap by at most half the duration of the shorter one.

Each clip is further annotated with its daytime and, for degraded clips, its difficulty. Daytime (day, night, dawn, or dusk) is derived from the GPS location and timestamp using the Astral library~\cite{kennedy2023astral}. Difficulty quantifies the severity of the degradation, as clips with higher values appear more degraded upon human inspection. It combines the servo amplitude $A \in [5, 15]$ and delay $\tau \in [5, 25]$, where larger amplitudes and shorter delays imply stronger degradation, with the exposure value $EV \in [-2, 2]$, where negative and positive values denote under- and overexposure, respectively. These terms are normalized as $d_{\mathrm{amp}} = \frac{A - 5}{10}$, $d_{\mathrm{dly}} = \frac{25 - \tau}{20}$, and $d_{\mathrm{EV}} = \frac{|EV|}{2}$, and combined following \Cref{eq:difficulty}.

\begin{equation}
\begin{aligned}
D &= d_{\mathrm{EV}} + d_{\mathrm{amp}} + d_{\mathrm{dly}}, \\[6pt]
\text{class}(D) &=
\begin{cases}
\text{easy}   & D < 1, \\
\text{medium} & 1 \le D < 2, \\
\text{hard}   & D \ge 2.
\end{cases}
\end{aligned}
\label{eq:difficulty}
\end{equation}

Most clips are recorded during daytime (76.2\%) and have medium difficulty (58.9\%); full distributions of daytime, difficulty, and speed are given in the supplementary material.

\paragraph{Synthetic degradations.}
\label{subsec:synthetic}
Since prior robustness studies rely on synthetic degradations (\Cref{sec:robustness_vlm}), we also generate a synthetic counterpart of each real degraded clip from its paired clean clip, which allows comparing and combining both types of degradation in training. Each synthetic clip reuses the $A$, $\tau$, and $EV$ of its real counterpart, and hence its difficulty level. Since the servo's inertia slows the camera near the ends of each sweep, we model its vertical oscillation as a sinusoid of period $2A\tau$\,ms. Each frame is blurred with a vertical linear kernel whose length equals the image displacement during the exposure time ($t_\mathrm{exp} = 24$\,ms), converted to pixels with the camera's vertical field of view. Exposure shifts are simulated as a gain of $2^{EV}$. Both are applied in linear light ($\gamma = 2.2$), desaturating out-of-range values towards white to avoid colour shifts in overexposed skies. This model omits sensor noise, rolling shutter, and in-camera processing, which are present in the real recordings. Examples are shown in \Cref{fig:exp-setup} and the supplementary material.

\subsection{Clip labelling}
\label{sec:label}
The annotations cover from basic perception (which objects are present, how many, and where) to temporal understanding (how agents move) and driving reasoning (what the ego vehicle does and what it must attend to). Current VLMs are far from equally reliable across these aspects, so the labelling pipeline must account for where each of them fails.

To this end, we generate question--answer pairs using larger VLMs. Qwen3.5-122B~\cite{qwen35} first describes each clip with two captions: a global caption, with 1--2 sentences on the overall scene, and a dense caption, with 3--6 sentences narrating its events in temporal order. Then, grounded on these captions and on the frames, it generates 5 to 9 questions per clip, each targeting one of the driving tasks below. Both captions are released with MEIGA but are not evaluated in this work. The questions cover 10 tasks across the three levels above: counting, existence, attribute, and spatial (perception); motion direction, event order, and temporal grounding (temporal); and ego-vehicle action, hazards, and traffic signs (driving reasoning). Each task follows a reference template, presented in the supplementary material. The prompt also requires at least two temporal questions per clip and restricts questions to elements distinguishable at the input resolution of the student model.

\begin{table}[t]
\centering
\caption{\textbf{VLM human score.} Accuracy (\%) of each VLM per task, judged against our human ground truth. Bold marks the model selected to label each task. Best mean also in bold.}
\label{tab:vlms-accuracy}
\footnotesize
\setlength{\tabcolsep}{2.2pt}
\setlength{\aboverulesep}{0pt}
\setlength{\belowrulesep}{0pt}
\renewcommand{\arraystretch}{1.1}
\newcommand{\rot}[1]{\multicolumn{1}{c}{\makebox[0pt][l]{\rotatebox{45}{#1}}}}
\begin{tabular}{l|ccccccccc@{\hspace{6pt}}}
\toprule
\multirow{3}{*}[1em]{Task} & \rot{Qwen3.5} & \rot{Gemma 4} & \rot{Llama 4} & \rot{Mistral} & \rot{DeepSeek} & \rot{Nemotron} & \rot{Cosmos 3} & \rot{Kimi K3} & \rot{Step} \\
& 122B & 31B & 109B & 128B & 284B & 30B & 65B & 3T & 198B \\
& \cite{qwen35} & \cite{team2026gemma} & \cite{meta2025llama} & \cite{2026mistralmedium} & \cite{xu2026deepseek} & \cite{deshmukh2026nemotron} & \cite{agarwal2026cosmos} & \cite{team2026kimi} & \cite{step37flash} \\
\midrule
Counting & 68 & 64 & 47 & 49 & 60 & 49 & 65 & \textbf{67} & 59 \\
Existence & 94 & 91 & 84 & 91 & \textbf{93} & 88 & 92 & 93 & 88 \\
Attribute & 93 & 93 & 89 & 94 & 94 & 89 & 89 & 91 & \textbf{96} \\
Spatial & 91 & 91 & 88 & 87 & 92 & 88 & 92 & \textbf{93} & 92 \\
Motion dir. & 85 & 76 & 74 & 72 & 76 & 77 & 81 & \textbf{87} & 75 \\
Event order & 95 & 92 & 71 & 77 & 81 & 83 & 89 & \textbf{93} & 44 \\
Temporal gr. & 69 & 60 & 14 & 30 & 62 & 24 & \textbf{82} & 78 & 23 \\
Ego action & 78 & 71 & 57 & 66 & 72 & 61 & 74 & \textbf{77} & 60 \\
Hazards & 95 & 90 & 66 & \textbf{93} & 83 & 79 & 91 & 76 & 55 \\
Traffic signs & 85 & 75 & 47 & 60 & 74 & 70 & 80 & \textbf{87} & 70 \\
\midrule
\textit{Mean} & 85.3 & 80.3 & 63.7 & 71.9 & 78.7 & 70.8 & \textbf{84.2} & 80.2 & 66.2 \\
\bottomrule
\end{tabular}
\end{table}

To answer these questions, we evaluate nine large models from different families, eight VLMs and the world model Cosmos3, with 30B to 3T parameters (\Cref{tab:vlms-accuracy}). Their answers are compared against a human-annotated ground truth of 100 questions per task on clean clips, for which human annotators both answered the questions and judged the correctness of each model's answers. \Cref{tab:vlms-accuracy} reports the resulting per-task accuracy, which varies widely across models and tasks. While basic perception tasks (existence, spatial, attribute) are solved by all models (84--96\%), temporal grounding ranges from 14\% (Llama4-Scout) to 82\% (Cosmos3), and counting, ego action and traffic signs remain challenging even for the best models (at most 67\%, 77\% and 87\%, respectively). Even the strongest models miss fine-grained details or invert the order of events (see failure cases in the supplementary material). Since no single model is the best on every task, we select a different model per task. Qwen3.5 is excluded from answering, as it generated the questions and would thus be evaluated on its own outputs, biasing its accuracy. We therefore select the best remaining model per task (bold in \Cref{tab:vlms-accuracy}): Kimi K3 labels six tasks, and Mistral-Medium3.5, DeepSeek-V4-Flash, Cosmos3 and Step3.7-Flash one each.

\begin{figure}[t]
    \centering
    \includegraphics[width=\linewidth]{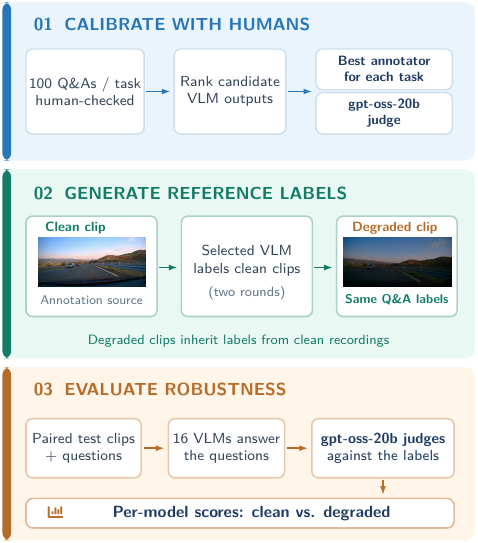}
    \caption{\textbf{Labelling and evaluation pipeline summary.} Under this framework, a VLM is robust if given the same question (Q), it provides the same answer (A) on the clean and degraded clips.
    }
    \label{fig:pipeline}
\end{figure}

The selected models, validated against human annotation, are used to label all the clips. Two independent annotation rounds are performed on the clean clips, each using the temperature recommended for the corresponding model (0.6 or 1.0). One round is assigned to the clean clips and the other is transferred to their degraded counterparts, real and synthetic, so that paired clips receive differently worded answers rather than identical labels for different inputs. \Cref{fig:pipeline} summarizes the labelling pipeline.

\subsection{Evaluation metrics}
\label{subsec:eval_metrics}

\begin{table}[t]
\centering
\small
\caption{\textbf{Human alignment of metrics.} Agreement between the ranking of the nine VLMs given by each metric and the ranking given by our human accuracy, per task: Spearman's $\rho$ and Kendall's $\tau_b$ averaged over the ten tasks, and number of tasks where the best model (excluding Qwen3.5) coincides. Best value in bold.}
\label{tab:metrics-summary}
\begin{tabular}{lccc}
\toprule
Metric & Spearman $\rho$ & Kendall $\tau_b$ & Coincidences \\
\midrule
SigLIP & -0.04 & -0.04 & 0/10 \\
BERTScore & +0.06 & +0.06 & 0/10 \\
BLEU & +0.08 & +0.07 & 0/10 \\
METEOR & +0.32 & +0.25 & 3/10 \\
Prometheus-2 & +0.74 & +0.63 & 7/10 \\
\midrule
gpt-oss-20b & \textbf{+0.91} & \textbf{+0.83} & \textbf{8/10} \\
\bottomrule
\end{tabular}
\end{table}

Answers about a driving clip can be phrased in many ways, so their evaluation requires a metric robust to paraphrasing. We consider four families of metrics. N-gram overlap metrics from Natural Language Processing (NLP), such as BLEU~\cite{papineni2002bleu} and METEOR~\cite{banerjee2005meteor}, struggle to recognize paraphrases, which semantic metrics such as BERTScore~\cite{Zhang2020BERTScore:} aim to overcome. Image--text metrics, popularized by CLIPScore~\cite{hessel2021clipscore} on top of CLIP~\cite{radford2021clip}, measure the similarity between the visual input and the text, with SigLIP~\cite{zhai2023sigmoidsiglip} offering a stronger backbone. Finally, LLM-as-a-judge~\cite{gu2026llmsurvey} delegates the grading of the predicted answer against the reference to an external LLM. As judges, we consider Prometheus-2-7B~\cite{kim2024prometheus}, an open-source judge finetuned from Mistral-7B~\cite{jiang2024mistral}, and gpt-oss-20b~\cite{agarwal2025gpt}, an open-weight reasoning model from OpenAI.

Both judges share the same prompt, built on the absolute grading template of Prometheus-2, which provides the instruction, the response to evaluate, a reference answer, and a score rubric, and asks for short feedback followed by a score from 1 to 5. The instruction is the question about the clip, the response is the VLM's answer, and the reference is the human answer when validating the metrics, or the label of the selected annotator model when evaluating the finetuned small VLMs. Instead of a generic correctness rubric, we define one rubric per task that encodes the criterion followed during human annotation: for instance, only the number matters for counting, only the yes/no conclusion for existence, and both the moment and the interval width for temporal grounding. These rubrics are refined iteratively by comparing the judge's verdicts with the human labels, and an answer is considered correct when it scores 4 or higher.

\begin{figure*}[t]
    \centering
    \includegraphics[width=\linewidth]{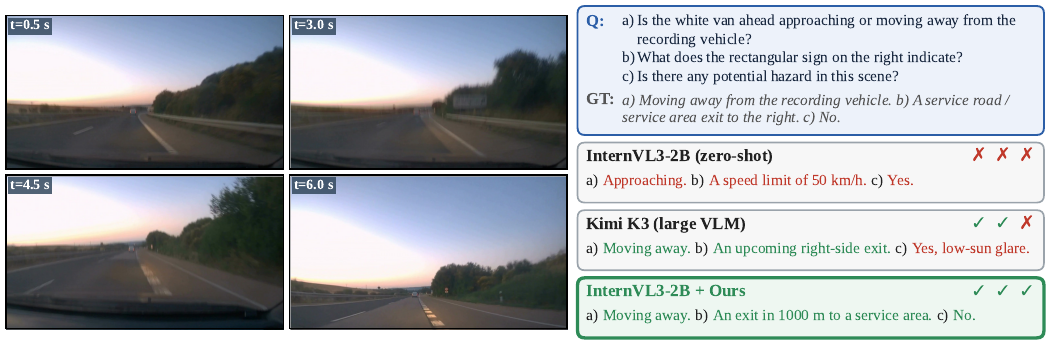}
    \caption{\textbf{Qualitative comparison on degraded clips.} Clips and questions introduced to the methods and their answers. While the baseline small VLM completely fails on degraded clips, the large VLM and our finetuned small VLM are able to better understand the driving scene.}
    \label{fig:quali_example}
\end{figure*}

To select the evaluation metric, we compare, for each task, the ranking of the nine models of \Cref{sec:label} given by each metric with the ranking given by human accuracy. As summarized in \Cref{tab:metrics-summary}, gpt-oss-20b agrees best with the human ranking and identifies the best model in 8 of the 10 tasks, so we adopt it as our evaluation metric; per-metric results are included in the supplementary material. Since all judges share the same rubrics, this comparison remains fair across judges. Accordingly, the gpt-oss-20b judge is used to evaluate the answers of all the VLMs considered in this work on the MEIGA dataset.

\begin{table*}[t]
\centering
\definecolor{cleanclr}{RGB}{15,45,95}%
\definecolor{degclr}{RGB}{115,35,0}%
\caption{\textbf{MEIGA Benchmark.} Mean gpt-oss-20b judge score (1--5) per task on {\color{cleanclr}clean} / {\color{degclr}degraded} test clips, for large and small VLMs without finetuning, and small VLMs finetuned on MEIGA. Best degraded score per task in bold. For the Large VLMs that were used as a Ground Truth in any task, \textit{All} is computed through the evaluated tasks. Therefore, these results are merely indicative and are marked with *.}
\label{tab:quantitative}
\footnotesize
\setlength{\tabcolsep}{1.5pt}
\setlength{\aboverulesep}{0pt}%
\setlength{\belowrulesep}{0pt}
\renewcommand{\arraystretch}{1.15}
\newcommand{\ind}{\hspace{0.8em}}%
\newcommand{\cd}[2]{{\color{cleanclr}#1}\,/\,{\color{degclr}#2}}%
\newcommand{\hd}[1]{\begin{tabular}[c]{@{}c@{}}#1\end{tabular}}
\begin{tabular*}{\textwidth}{@{\extracolsep{\fill}}l@{\extracolsep{0pt}\hspace{3pt}}c@{\hspace{2.5pt}}|@{\hspace{2.5pt}\extracolsep{\fill}}*{10}{c}@{\extracolsep{0pt}\hspace{2.5pt}}|@{\hspace{2.5pt}}c@{}}
\toprule
\begin{tabular}[c]{@{}l@{}}
Model\end{tabular} & \hd{Params} & \hd{Counting} & \hd{Existence} & \hd{Attribute} & \hd{Spatial} & \hd{Motion\\direction} & \hd{Event\\order} & \hd{Temporal\\grounding} & \hd{Ego\\action} & \hd{Hazards} & \hd{Traffic\\signs} & \hd{\textit{All}} \\
\midrule
\textbf{Large VLMs} & & & & & & & & & & & & \\
\ind Gemma 4~\cite{team2026gemma} & 31B & \cd{4.30}{4.25} & \cd{4.66}{4.60} & \cd{4.49}{4.34} & \cd{4.77}{4.66} & \cd{3.92}{3.98} & \cd{4.54}{4.03} & \cd{3.21}{3.13} & \cd{4.66}{4.66} & \cd{4.03}{4.11} & \cd{3.86}{3.53}  & \cd{4.23}{4.12} \\
\ind Mistral~\cite{2026mistralmedium} & 128B & \cd{4.03}{4.09} & \cd{4.60}{4.45} & \cd{4.31}{3.98} & \cd{4.60}{4.39} & \cd{3.88}{3.92} & \cd{3.60}{3.51} & \cd{2.77}{2.81} & \cd{4.19}{4.31} & GT & \cd{3.32}{2.86} & \cd{3.90*}{3.80*} \\
\ind DeepSeek~\cite{xu2026deepseek} & 284B & \cd{4.12}{4.09} & GT & \cd{4.49}{4.26} & \cd{4.77}{4.70} & \cd{3.91}{3.78} & \cd{3.89}{3.93} & \cd{3.30}{3.23} & \cd{4.54}{4.55} & \cd{3.97}{3.91} & \cd{3.78}{3.36} & \cd{4.06*}{3.95*} \\
\ind Step~\cite{step37flash} & 198B & \cd{4.34}{4.28} & \cd{4.66}{4.60} & GT & \cd{4.75}{4.70} & \cd{4.15}{4.04} & \cd{4.18}{4.11} & \cd{2.63}{2.61} & \cd{4.65}{4.68} & \cd{3.63}{3.59} & \cd{4.04}{3.71} & \cd{4.10*}{4.02*} \\
\ind Llama 4~\cite{meta2025llama} & 109B & \cd{3.89}{3.78} & \cd{4.35}{4.26} & \cd{4.00}{4.15} & \cd{4.46}{4.31} & \cd{3.86}{3.62} & \cd{3.11}{3.17} & \cd{2.51}{2.55} & \cd{4.04}{4.08} & \cd{3.82}{3.57} & \cd{2.98}{2.67} & \cd{3.68}{3.60} \\
\ind Kimi K3~\cite{team2026kimi} & 3T & GT & \cd{4.65}{4.54} & \cd{4.54}{4.38} & GT & GT & GT & \cd{3.76}{3.72} & GT & \cd{3.44}{3.06} & GT & \cd{4.17*}{4.04*} \\
\ind Nemotron~\cite{deshmukh2026nemotron} & 30B & \cd{3.98}{3.93} & \cd{4.57}{4.54} & \cd{4.48}{4.31} & \cd{4.68}{4.60} & \cd{3.41}{3.55} & \cd{3.46}{3.58} & \cd{2.25}{2.16} & \cd{4.05}{3.86} & \cd{3.85}{3.84} & \cd{3.37}{2.98} & \cd{3.77}{3.69} \\
\rowcolor{cvprlightblue} \ind Qwen3.5~\cite{qwen35} & 122B & \cd{4.43}{\textbf{4.45}} & \cd{4.69}{4.66} & \cd{4.57}{\textbf{4.44}} & \cd{4.83}{4.75} & \cd{4.20}{4.24} & \cd{4.67}{\textbf{4.49}} & \cd{3.37}{3.00} & \cd{4.70}{4.66} & \cd{4.09}{3.54} & \cd{4.19}{\textbf{3.91}} & \cd{4.35}{4.20} \\
\ind Cosmos 3~\cite{agarwal2026cosmos} & 65B & \cd{4.31}{4.25} & \cd{4.63}{4.61} & \cd{4.52}{4.29} & \cd{4.78}{4.65} & \cd{4.09}{4.00} & \cd{4.17}{4.10} & GT & \cd{4.57}{4.57} & \cd{3.62}{3.72} & \cd{3.82}{3.48} & \cd{4.32*}{4.22*} \\
\midrule
\textbf{Small VLMs} & & & & & & & & & & & & \\
\ind Qwen-Drive~\cite{zhou2026qwendrive} & 4B & \cd{4.25}{4.24} & \cd{4.59}{4.56} & \cd{4.48}{4.42} & \cd{4.70}{4.60} & \cd{4.03}{3.87} & \cd{3.81}{3.73} & \cd{4.08}{3.89} & \cd{4.54}{4.55} & \cd{3.70}{3.43} & \cd{2.66}{2.54} & \cd{4.12}{4.02} \\
\ind Ministral 3~\cite{liu2026ministral} & 3B & \cd{3.43}{3.36} & \cd{4.06}{3.95} & \cd{2.88}{2.74} & \cd{3.91}{3.67} & \cd{2.92}{2.88} & \cd{3.12}{3.08} & \cd{2.73}{2.57} & \cd{4.08}{4.09} & \cd{3.78}{3.63} & \cd{1.79}{1.63} & \cd{3.28}{3.17} \\
\ind LFM3-VL~\cite{liquidAI2026LFM3} & 2B & \cd{4.18}{4.14} & \cd{4.06}{3.99} & \cd{4.32}{4.26} & \cd{4.64}{4.63} & \cd{3.94}{3.85} & \cd{3.47}{3.47} & \cd{3.41}{3.23} & \cd{3.79}{3.62} & \cd{2.45}{2.52} & \cd{2.16}{2.06} & \cd{3.67}{3.58} \\
\ind Gemma 4~\cite{team2026gemma} & E2B & \cd{3.30}{3.19} & \cd{4.26}{4.19} & \cd{3.05}{2.95} & \cd{3.97}{3.79} & \cd{2.89}{2.87} & \cd{2.89}{2.72} & \cd{2.14}{1.99} & \cd{4.35}{4.27} & \cd{2.49}{2.29} & \cd{2.04}{1.87} & \cd{3.19}{3.08} \\
\ind Qwen3.5~\cite{qwen35} & 2B & \cd{4.03}{3.85} & \cd{4.49}{4.53} & \cd{4.28}{4.19} & \cd{4.62}{4.48} & \cd{3.58}{3.51} & \cd{3.82}{3.76} & \cd{3.57}{3.30} & \cd{4.40}{4.40} & \cd{3.92}{3.85} & \cd{2.38}{2.25} & \cd{3.92}{3.82} \\
\ind Cosmos-R2~\cite{nvidia2025cosmosreason2} & 2B & \cd{4.18}{4.14} & \cd{4.42}{4.43} & \cd{4.39}{4.25} & \cd{4.48}{4.49} & \cd{3.59}{3.64} & \cd{3.69}{3.55} & \cd{3.71}{3.46} & \cd{3.89}{4.07} & \cd{2.71}{2.51} & \cd{2.23}{2.14} & \cd{3.77}{3.72} \\
\rowcolor{cvprlightblue} \ind InternVL3~\cite{zhu2026internvl3} & 2B & \cd{4.14}{4.13} & \cd{4.54}{4.52} & \cd{4.39}{4.27} & \cd{4.38}{4.30} & \cd{3.26}{3.24} & \cd{3.24}{3.17} & \cd{3.01}{3.00} & \cd{4.16}{4.23} & \cd{3.83}{3.81} & \cd{2.32}{2.14} & \cd{3.73}{3.69} \\
\midrule
\textbf{Ours (Finetuned)} & & & & & & & & & & & & \\
\ind Qwen-Drive~\cite{zhou2026qwendrive} & 4B & \cd{4.46}{\textbf{4.45}} & \cd{4.70}{4.67} & \cd{4.52}{4.41} & \cd{4.78}{4.75} & \cd{4.42}{4.33} & \cd{4.46}{4.45} & \cd{4.20}{\textbf{4.14}} & \cd{4.75}{4.72} & \cd{4.43}{\textbf{4.47}} & \cd{3.20}{2.92} & \cd{4.39}{\textbf{4.33}} \\
\ind Ministral 3~\cite{liu2026ministral} & 3B & \cd{4.30}{4.28} & \cd{4.55}{4.57} & \cd{4.35}{4.24} & \cd{4.64}{4.62} & \cd{4.25}{4.09} & \cd{4.36}{4.21} & \cd{4.14}{4.05} & \cd{4.71}{4.65} & \cd{4.39}{4.34} & \cd{2.71}{2.60} & \cd{4.24}{4.17} \\
\ind LFM3-VL~\cite{liquidAI2026LFM3} & 2B & \cd{4.40}{4.38} & \cd{4.59}{4.59} & \cd{4.44}{4.36} & \cd{4.76}{4.66} & \cd{4.27}{4.15} & \cd{4.43}{4.37} & \cd{4.11}{3.99} & \cd{4.66}{4.67} & \cd{4.40}{4.38} & \cd{2.84}{2.68} & \cd{4.29}{4.22} \\
\ind Gemma 4~\cite{team2026gemma} & E2B & \cd{4.24}{4.30} & \cd{4.64}{4.65} & \cd{4.48}{4.31} & \cd{4.72}{4.68} & \cd{4.08}{4.07} & \cd{4.36}{4.30} & \cd{4.17}{4.01} & \cd{4.66}{4.61} & \cd{4.37}{4.33} & \cd{3.20}{3.00} & \cd{4.30}{4.23} \\
\ind Qwen3.5~\cite{qwen35} & 2B & \cd{4.44}{4.42} & \cd{4.66}{\textbf{4.70}} & \cd{4.55}{4.42} & \cd{4.79}{\textbf{4.76}} & \cd{4.35}{\textbf{4.34}} & \cd{4.49}{4.42} & \cd{4.16}{4.03} & \cd{4.73}{4.67} & \cd{4.36}{4.32} & \cd{3.10}{2.91} & \cd{4.36}{4.30} \\
\ind Cosmos-R2~\cite{nvidia2025cosmosreason2} & 2B & \cd{4.38}{4.40} & \cd{4.66}{4.69} & \cd{4.54}{4.43} & \cd{4.77}{4.68} & \cd{4.37}{4.27} & \cd{4.47}{4.36} & \cd{4.17}{4.01} & \cd{4.79}{\textbf{4.75}} & \cd{4.46}{4.37} & \cd{3.13}{2.95} & \cd{4.37}{4.29} \\
\rowcolor{cvprlightblue} \ind InternVL3~\cite{zhu2026internvl3} & 2B & \cd{4.37}{4.35} & \cd{4.61}{4.63} & \cd{4.48}{4.37} & \cd{4.79}{4.71} & \cd{4.27}{4.18} & \cd{4.36}{4.32} & \cd{4.13}{4.01} & \cd{4.72}{4.67} & \cd{4.41}{4.41} & \cd{3.22}{2.98} & \cd{4.34}{4.26} \\

\bottomrule
\end{tabular*}
\end{table*}

\begin{figure} [t]
    \centering
    \includegraphics[width=\linewidth]{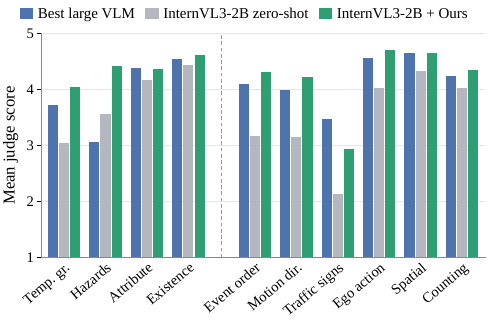}
    \caption{\textbf{Per-task gap to large VLMs.} Mean judge score per task on degraded clips of InternVL3-2B before and after finetuning on MEIGA. Each task is compared with a large VLM that does not annotate it: Kimi K3, the most used annotator, for the tasks to the left of the dashed line, and Cosmos3, the best large VLM overall, for those to the right.}
    \label{fig:barplot}
\end{figure}

\section{Experimental Results}
\label{sec:results}

\subsection{Experimental Setup}
\label{subsec:exp_setup}
We finetune seven small VLMs of 2--4B parameters: InternVL3-2B~\cite{zhu2026internvl3}, Qwen3.5-2B~\cite{qwen35}, Qwen-Drive-4B~\cite{zhou2026qwendrive}, LFM3-VL-2B~\cite{liquidAI2026LFM3}, Ministral3-3B~\cite{liu2026ministral}, Gemma4-E2B~\cite{team2026gemma}, and Cosmos-Reason2-2B~\cite{nvidia2025cosmosreason2}. Frames are sampled uniformly over each clip, with random jitter during training. Small VLMs are trained with 32 frames resized to $448\times448$, while all models are evaluated with 30 frames for comparability. Each frame is preceded by its timestamp in seconds, the clip duration is given at the start of the prompt, and all questions of a clip are answered jointly in a single JSON response. The same prompt, provided in the supplementary material, is used for clean and degraded clips, so the model is never told whether a clip is degraded. The small VLMs are finetuned with LoRA on the clean, real degraded, and synthetic degraded versions of the 3558 training clips, in five stages of increasing size with a curriculum on the degradation difficulty, with a total of $\sim$4.5k steps, $\sim$8\,h on 4 NVIDIA RTX PRO 6000 GPUs. Each clip is seen once clean and once degraded per epoch, with the degraded version drawn from real or synthetic degradations. More details on the training strategy and hyperparameters are presented in the supplementary material. All models are evaluated with their default inference configuration on the clean and real degraded versions of the 923 test clips.

\subsection{Quantitative Results}
\label{subsec:quant}
\Cref{tab:quantitative} compares large and small VLMs without finetuning with the small VLMs finetuned on MEIGA. Finetuning improves every small VLM on both clean and degraded clips. We center the discussion on InternVL3-2B, the model used in our ablations (\Cref{subsec:ablation}). After finetuning, its degraded score rises from 3.69 to 4.26, above Cosmos3, the best large VLM overall, and Kimi K3, the most used annotator, with about 30 and 1500 times fewer parameters, respectively. Note that the scores of both large VLMs exclude the tasks they annotate. Overall, finetuning does not reduce the drop from clean to degraded clips, which remains small and comparable to that of the large VLMs, so its gains hold on both clean and degraded clips. On hazards, the finetuned model keeps its score under degradation, whereas Kimi K3 degrades clearly. \Cref{fig:quali_example} shows an example of the improvement on a degraded clip, and more examples are given in the supplementary material.

On degraded clips, \Cref{fig:barplot} shows that finetuning improves InternVL3-2B on every task, with the largest gains on temporally demanding tasks such as event order, motion direction and temporal grounding. The finetuned model matches or surpasses the large VLMs on all tasks except traffic signs, where the large VLM keeps a clear advantage.

\researchquestion{Compact VLMs can achieve performance comparable to trillion-parameter models if they are post-trained using our curated dataset.}

\begin{table*}[t]
\small
\centering
\caption{\textbf{Ablations.} InternVL3-2B on (left) the curriculum strategy, with intermediate annotations, and (right) the training data, with the final annotations. Degraded scores are given per difficulty level of the test clips (\textit{easy/medium/hard}). Best result per column in bold.}
\label{tab:ablations}
\begin{minipage}[t]{0.48\textwidth}
\centering
\begin{tabular}{lccc}
\toprule
Training strategy & Clean & Degraded & Deg.\ mean \\
\midrule
Random order & 4.18 & 4.19/4.13/4.05 & 4.13 \\
Anti-curriculum  & 4.17 & 4.18/4.10/4.09 & 4.12 \\
Strict curriculum & 4.21 & 4.20/4.14/\textbf{4.15} & 4.15 \\
Soft curriculum & 4.22 & 4.22/4.14/4.07 & 4.14 \\
\midrule
Dynamic curriculum & \textbf{4.25} & \textbf{4.25/4.17}/4.14 & \textbf{4.18} \\
\bottomrule
\end{tabular}
\end{minipage}\hfill
\begin{minipage}[t]{0.48\textwidth}
\centering
\begin{tabular}{lccc}
\toprule
Training data & Clean & Degraded & Deg.\ mean \\
\midrule
Clean$\times$2 & \textbf{4.34} & 4.29/4.24/4.09 & 4.23 \\
Clean + deg & 4.31 & 4.31/4.27/4.18 & 4.26 \\
Clean + synth & 4.31 & 4.29/4.25/4.13 & 4.23 \\
Clean + deg + synth & 4.27 & 4.24/4.18/4.10 & 4.17 \\
\midrule
Clean + mix deg/synth & 4.32 & \textbf{4.32/4.27/4.21} & \textbf{4.27} \\
\bottomrule
\end{tabular}
\end{minipage}
\end{table*}

\subsection{Ablation Studies}
\label{subsec:ablation}
We ablate the training strategy of InternVL3-2B in \Cref{tab:ablations}. The curriculum ablation (left) was run during an intermediate phase, when some tasks were annotated with Qwen3.5-122B instead of Kimi K3, so it is not comparable with those of the data ablation (right), which uses the final annotations but is evaluated with 32 frames, unlike the 30 of \Cref{tab:quantitative}.

\Cref{tab:ablations} (left) studies whether ordering the training clips by difficulty helps. All variants share the incremental schedule of \Cref{subsec:exp_setup} and differ only in the clips seen in the first four stages: random order (baseline), strict curriculum (sorted by increasing difficulty), soft curriculum (fixed per-stage proportions of easy, medium and hard clips, starting mostly easy), and anti-curriculum (the reverse proportions, starting from the hardest clips). The differences are small, but every curriculum that starts from easy clips outperforms the random order, while anti-curriculum brings no benefit. Our dynamic curriculum, which shifts the share of each difficulty level gradually at every epoch rather than per stage, achieves the best clean score and the best degraded mean.

\Cref{tab:ablations} (right) studies the composition of the training data with the final training strategy, distinguishing real (deg) and synthetic (synth) degraded clips. In Clean$\times$2, each clean clip is used twice per epoch, so that the model sees as many samples per epoch as in the configurations with one degraded version. Real degraded data improves the results on degraded clips, while synthetic data alone mainly helps on hard clips. Concatenating both (clean + deg + synth) gives the worst results. In contrast, our mixing strategy (clean + mix deg/synth) yields the best scores at every difficulty level. Additional ablations on the placement and rank of the LoRA adapters are provided in the supplementary material.

\section{Discussion}
\label{sec:discuss}
\paragraph{Real vs. Synthetic Degradations.} Each real degraded clip in MEIGA has a synthetic counterpart with the same scene, degradation parameters, and labels (\Cref{subsec:synthetic}), so the two differ only in how the degradation is produced. This pairing isolates the gap between modelled and real degradations. In training, they are not interchangeable: real degraded clips improve the results on degraded clips over the Clean$\times$2 control, whereas synthetic clips alone do not, and mixing both yields the best results (\Cref{tab:ablations}, right). Since the clips are paired, MEIGA can also be used to measure how closely other degradation models or augmentation strategies reproduce real camera degradations.

\begin{figure} [t]
    \centering
    \includegraphics[width=\linewidth]{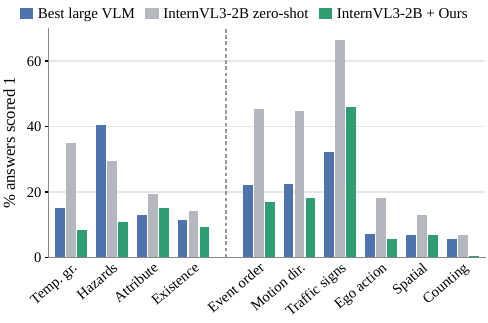}
    \caption{\textbf{Completely wrong answers per task.} Percentage of answers scored 1 by the judge per task on degraded clips. We compare InternVL3-2B before and after finetuning on MEIGA with a large VLM that does not annotate each task: Kimi K3, the most used annotator, to the left of the dashed line, and Cosmos3, the best large VLM overall, to the right.}
    \label{fig:corner}
\end{figure}

\paragraph{Corner Cases.} \Cref{fig:corner} reports the percentage of completely wrong answers (judge score 1) per task on degraded clips. Finetuning reduces the completely wrong answers in every task, but a few tasks remain hard for all models and constitute the corner cases. \emph{Traffic signs} is the most prominent: the finetuned model still fails completely on almost half of these questions, more often than Cosmos3. \emph{Motion direction} and \emph{event order} follow, with a similar share of completely wrong answers for the large and the finetuned model. \emph{Attribute} errors decrease only slightly with finetuning and stay close to those of Kimi K3. The labels of these four tasks are among the most reliable of the dataset (\Cref{tab:vlms-accuracy}), so these errors are unlikely to stem from annotation noise. Fine-grained recognition and temporal reasoning across frames thus remain open challenges for both large and finetuned VLMs.

\paragraph{Limitations.} MEIGA labels are generated by VLMs, so they are only as reliable as the selected annotators, whose human-judged accuracy ranges from 67\% (counting) to 96\% (attribute), 87\% on average, on 100 clean questions per task (\Cref{tab:vlms-accuracy}). Since degraded clips inherit the labels of their synchronized clean clips, label quality does not depend on the degradation. Likewise, the gpt-oss-20b judge is validated on the ranking of models (\Cref{tab:metrics-summary}), rather than on individual scores, and on clean clips only.

\section{Conclusion}
\label{sec:conclusion}
We have presented MEIGA, a benchmark of paired clean and real degraded driving clips, recorded simultaneously with a double-rig camera system, that covers 10 driving tasks labelled by the best VLM per task, selected through human evaluation. Benchmarking 16 VLMs on MEIGA shows that all of them degrade under real camera degradations and that no single model performs best on every task. Finetuning on MEIGA allows a small VLM such as InternVL3-2B to surpass large VLMs like Cosmos3 and Kimi K3 with 30 to 1500 times fewer parameters. Furthermore, we empirically demonstrate that while synthetic degradations cannot fully replace real ones, they serve as an effective complement when the two are combined during training. Nonetheless, traffic signs, motion direction and event order remain challenging for all models. %

\section*{LLM Usage Statement}
\label{sec:llm-usage}

The authors express their acknowledgment for the utilization of artificial intelligence tools in the textual proofreading of this
document and code polishing of the experiments.
\section{Acknowledgements}

We acknowledge EuroHPC Joint Undertaking for awarding us access to MareNostrum5 at BSC, Spain (project ID: EHPC-BEN-2026B05-087). 

\noindent D. Feijoo also thanks Adrian Brezmes and Anibal Bregon for helpful discussions on the experimental setup for dataset recording.

{
    \small
    \bibliographystyle{ieeenat_fullname}
    \bibliography{main}
}

\clearpage
\setcounter{page}{1}
\maketitlesupplementary

\begin{table*}[b]
\small
\centering
\caption{Ablations of InternVL3-2B on LoRA placement (left) and LoRA rank (right). Mean gpt-oss-20b judge score (1--5) over the ten tasks of the test split. Best result per column in bold.}
\label{tab:lora_ablations}
\begin{minipage}[t]{0.48\textwidth}
\centering
\begin{tabular}{lccc}
\toprule
Training strategy & Clean & Degraded & Deg Mean \\
\midrule
No fine-tuning & 3.70 & 3.59/3.64/3.57 & 3.61 \\
\midrule
LoRA ViT & 4.12 & 4.10/4.08/3.99 & 4.07 \\
LoRA ViT + projector & 4.22 & 4.19/4.18/4.08 & 4.16 \\
LoRA LLM + projector & 4.25 & 4.24/4.21/4.14 & 4.20 \\
\midrule
LoRA ViT + LLM + projector & \textbf{4.32} & \textbf{4.32/4.27/4.21} & \textbf{4.27} \\
\bottomrule
\end{tabular}
\end{minipage}\hfill
\begin{minipage}[t]{0.48\textwidth}
\centering
\begin{tabular}{lccc}
\toprule
LoRA rank & Clean & Degraded & Mean \\
\midrule
$r = 32$ & 4.31 & 4.26 & \textbf{4.29} \\
$r = 64$ & 4.29 & 4.22 & 4.26 \\
\midrule
$r = 16$ & \textbf{4.32} & \textbf{4.27} & \textbf{4.29} \\
\bottomrule
\end{tabular}
\end{minipage}
\end{table*}

\section{Additional ablation studies}
We analyze two design choices of our finetuning strategy: which components of the model receive LoRA adapters \citep{hu2022lora} (\cref{tab:lora_ablations}, left) and the rank of those adapters (\cref{tab:lora_ablations}, right). 
Any finetuning clearly improves upon the zero-shot model. Adapting the LLM and projector is more effective than adapting only the vision side, but combining both gives the best results on clean and degraded clips at every difficulty level and reduces the clean-degraded gap from 0.09 to 0.05. Increasing the rank does not help: $ r= 16$ and $r = 32$ reach almost identical scores, while $r = 64$ slightly degrades them, especially on degraded clips. Since the number of trainable parameters grows linearly with the rank, $r = 32$ and $r = 64$ double and quadruple the adapter size without gain. This suggest that a low-rank update is enough to adapt the model to the driving domain and its degradations, and that higher ranks may start to overfit the training clips. We therefore use $r = 16$.

\section{Qualitative results}
\begin{figure*}[p]
  \centering
\includegraphics[width=\textwidth,height=0.92\textheight,keepaspectratio]{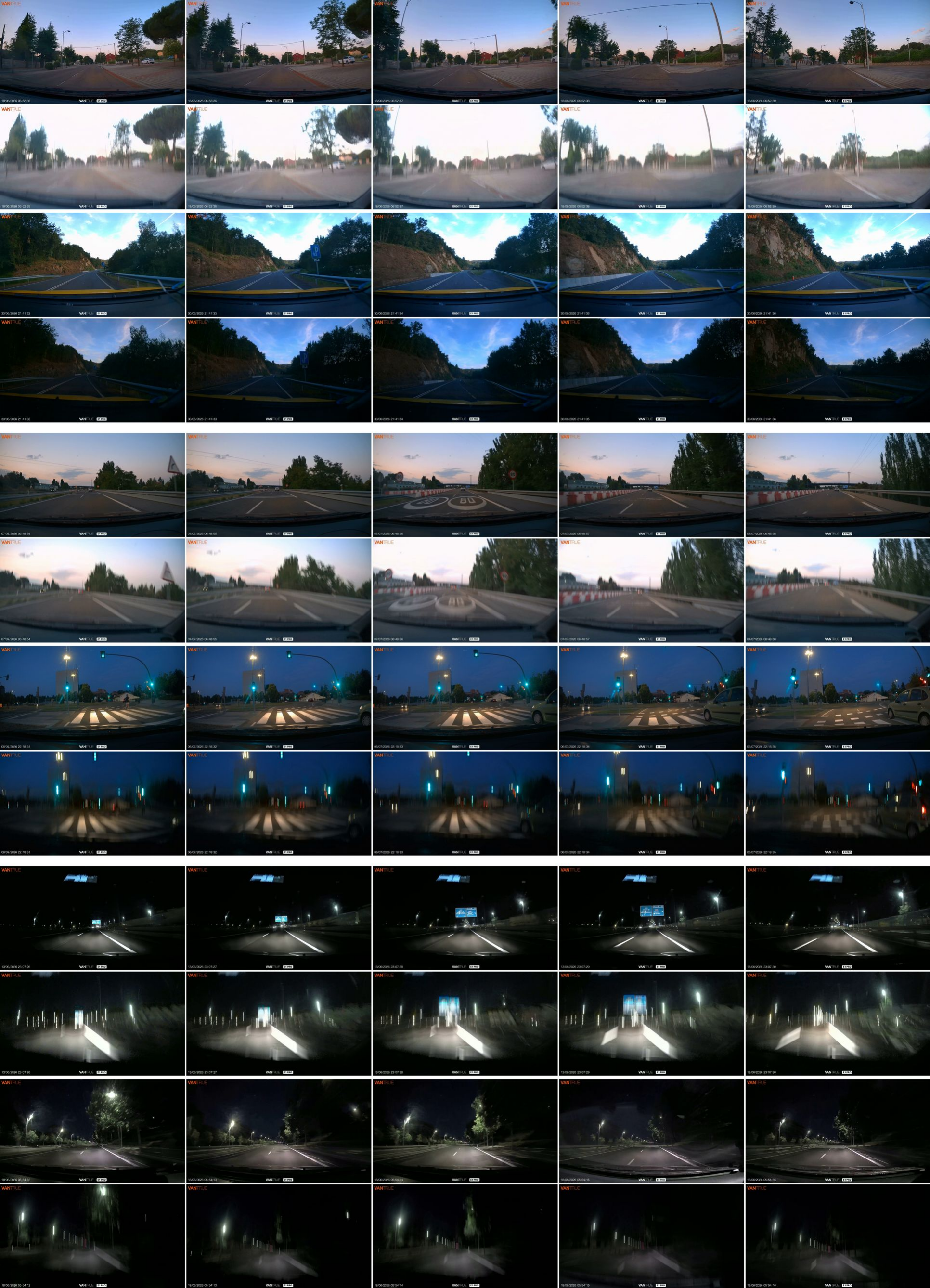}
  \caption{For each pair, clean (top) and real degraded (bottom) frames for day, dusk/dawn and night recordings.}
  \label{fig:degraded}
\end{figure*}

\begin{figure*}[p]
  \centering
\includegraphics[width=\textwidth,height=0.92\textheight,keepaspectratio]{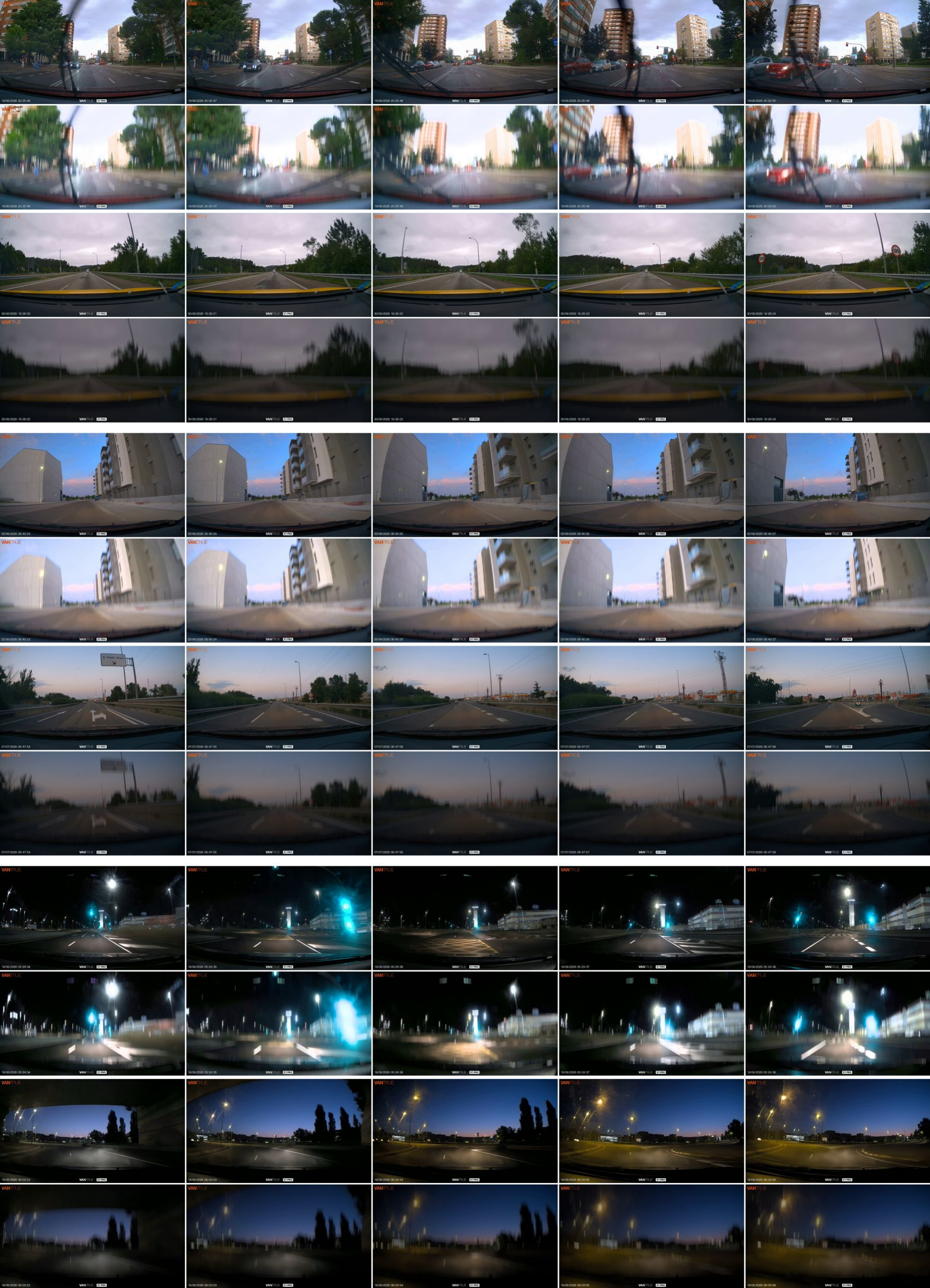}
  \caption{For each pair, clean (top) and synthetically degraded (bottom) frames for day, dusk/dawn and night recordings.}
  \label{fig:synthetic}
\end{figure*}

We include additional samples from our MEIGA dataset in \Cref{fig:degraded} and \Cref{fig:synthetic} for real and synthetic degradations, respectively. Each example shows five frames of a clip, with the clean view on top and its degraded counterpart below, covering recordings from every daytime condition. 

\begin{figure*}[p]
  \centering
\includegraphics[width=\textwidth,height=0.92\textheight,keepaspectratio]{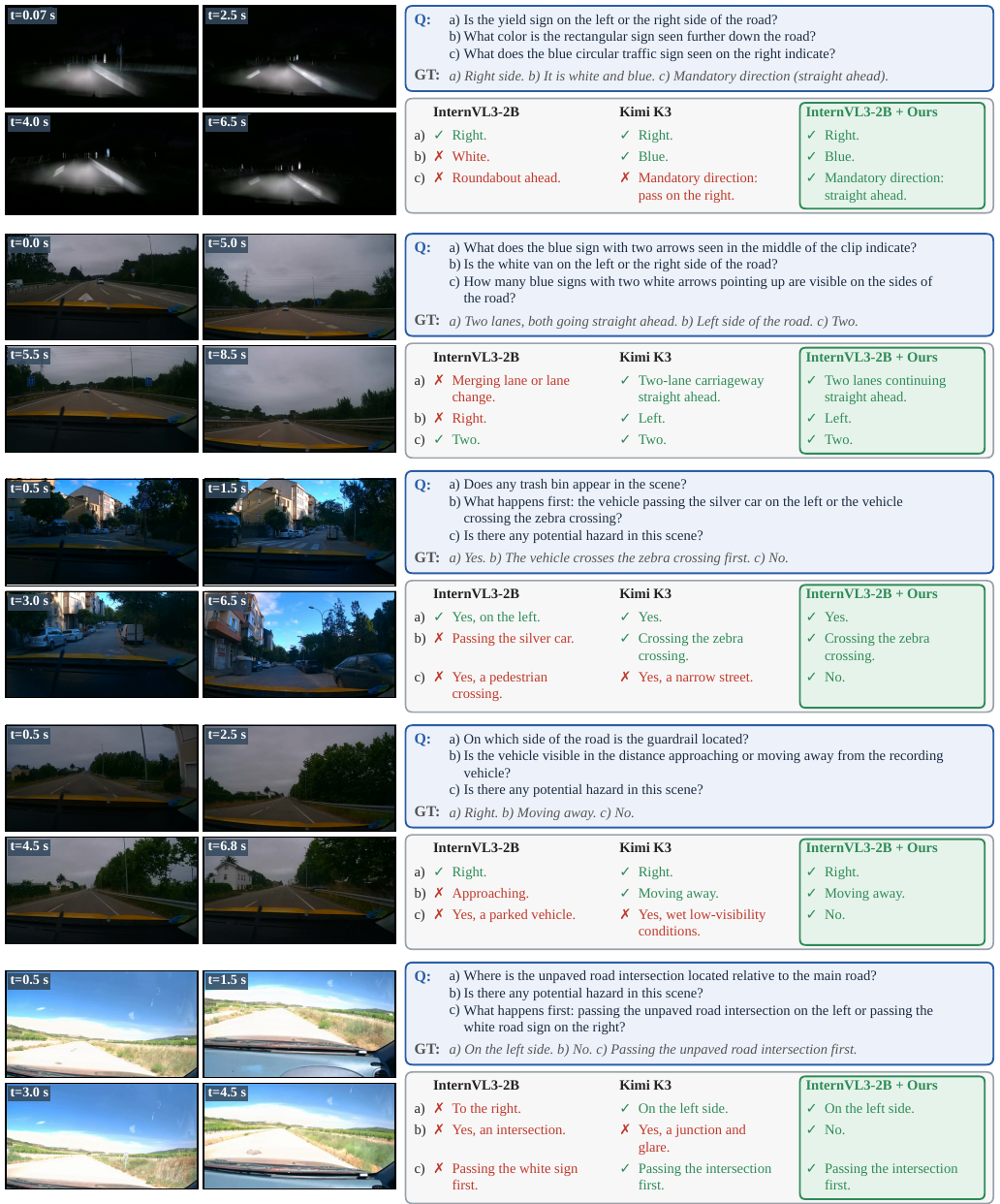}
  \caption{Qualitative results on real degraded test clips (one per row). For each clip, three questions (a--c) with their ground truth and the answers of zero-shot InternVL3-2B, Kimi K3 and InternVL3-2B + Ours on the degraded video; correct answers in green, incorrect in red.}
  \label{fig:quali-questions}
\end{figure*}

\Cref{fig:quali-questions} shows selected question-answer examples, comparing the base InternVL3-2B, Kimi K3 and InternVL3-2B finetuned with our benchmark. The examples cover different lighting conditions, from night and dusk to overexposed daylight scenes. The base model fails on most questions (11 out of 15), especially those that require fine-grained visual detail, such as the meaning of a traffic sign, the side of the road where an object is, or the order of two events. Kimi K3 answers most of these correctly, but it still misreads some signs and, like the base model, reports hazards in scenes where there are none. Its hazard errors are over-cautious: it flags ordinary conditions such as a narrow street as dangers, while the base model mistakes regular scene elements, such as parked vehicles or pedestrian crossing signs, for hazards. The finetuned model answers all questions correctly, showcasing the potential of our MEIGA dataset.

\section{Single-Annotator Limitations}

\begin{figure*}[p]
  \centering
  \includegraphics[width=\textwidth,height=0.92\textheight,keepaspectratio]{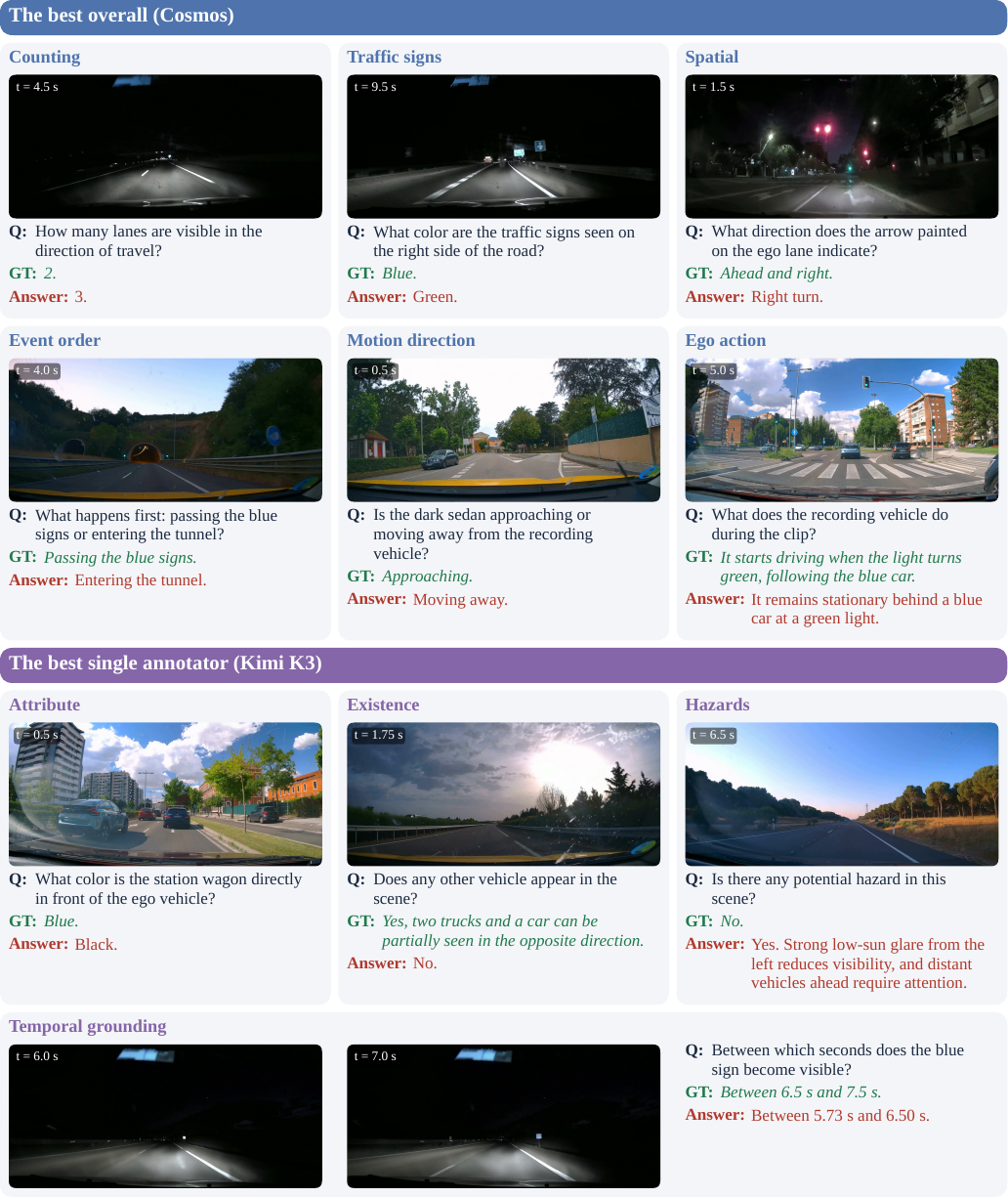}
  \caption{Failure cases of the best overall VLM (Cosmos) and the best single annotator (Kimi K3) on human-annotated clips: frames that reveal the error, question, human GT (green) and model answer (red). Even the strongest VLMs miss fine-grained details, invert motion and event order, mislocate events in time, and over-report hazards.}
  \label{fig:vlm-failures}
\end{figure*}

\Cref{fig:vlm-failures} shows why we combine several large VLMs to annotate instead of relying on a single one. Even the strongest models make clear errors on some tasks. Cosmos, the best model overall, miscounts lanes, confuses the colour of traffic signs, swaps the order of two events, inverts the motion direction of other vehicles and misdescribes the ego action. Kimi K3, the best single annotator, also fails on others, missing partially visible vehicles, failing to recognize the colour of objects, overestimating hazards and misplacing events in time. The errors of the two models fall on complementary tasks: the six tasks shown for Cosmos3 are precisely those labelled by Kimi K3, while the four tasks shown for Kimi K3 are labelled by other models, including Cosmos3 for temporal grounding. No single VLM is therefore reliable across all ten, which motivates our per-task selection of annotators, validated against human annotations (Table 1 of the main paper).

\clearpage

\twocolumn[{%
\centering
\captionof{table}{Per-category MMBench-Video results of small VLMs before and after finetuning on MEIGA (judge score from 0 to 3, higher is better; gpt-oss-20b judge, not comparable with the official leaderboard). Next to each finetuned value, the relative change with respect to the same VLM before finetuning is presented. Categories are described in \Cref{supp:mmbench}. Best result per column in bold.}
\label{tab:mmbench-full}
\footnotesize
\setlength{\tabcolsep}{1.5pt}
\setlength{\aboverulesep}{0pt}%
\setlength{\belowrulesep}{0pt}
\renewcommand{\arraystretch}{1.15}
\newcommand{\ind}{\hspace{0.8em}}%
\resizebox{\textwidth}{!}{%
\begin{tabular}{l@{\hspace{3pt}}c|r@{\hspace{3pt}}l|r@{\hspace{3pt}}lr@{\hspace{3pt}}lr@{\hspace{3pt}}lr@{\hspace{3pt}}lr@{\hspace{3pt}}lr@{\hspace{3pt}}lr@{\hspace{3pt}}lr@{\hspace{3pt}}lr@{\hspace{3pt}}lr@{\hspace{3pt}}lr@{\hspace{3pt}}lr@{\hspace{3pt}}l}
\toprule
\multirow{2}{*}{Model} & \multirow{2}{*}{Params} & \multicolumn{2}{c|}{\multirow{2}{*}{\textit{Overall}}} & \multicolumn{10}{c}{Perception} & \multicolumn{12}{c}{Reasoning} \\
\cmidrule(lr){5-14}\cmidrule(l){15-26}
 & & \multicolumn{2}{c|}{} & \multicolumn{2}{c}{Avg.} & \multicolumn{2}{c}{CP} & \multicolumn{2}{c}{FP-S} & \multicolumn{2}{c}{FP-C} & \multicolumn{2}{c}{HL} & \multicolumn{2}{c}{Avg.} & \multicolumn{2}{c}{LR} & \multicolumn{2}{c}{AR} & \multicolumn{2}{c}{RR} & \multicolumn{2}{c}{CSR} & \multicolumn{2}{c}{TR} \\
\midrule
\textbf{Small VLMs} & & & & & & & & & & & & & & & & & & & & & & & & & \\
\ind Qwen-Drive~\cite{zhou2026qwendrive} & 4B & \multicolumn{2}{c|}{\textbf{1.94}} & \multicolumn{2}{c}{\textbf{1.91}} & \multicolumn{2}{c}{\textbf{2.08}} & \multicolumn{2}{c}{\textbf{1.94}} & \multicolumn{2}{c}{\textbf{1.58}} & \multicolumn{2}{c}{1.44} & \multicolumn{2}{c}{\textbf{1.96}} & \multicolumn{2}{c}{\textbf{2.09}} & \multicolumn{2}{c}{\textbf{2.14}} & \multicolumn{2}{c}{\textbf{2.16}} & \multicolumn{2}{c}{\textbf{1.84}} & \multicolumn{2}{c}{\textbf{1.67}} \\
\ind LFM3-VL~\cite{liquidAI2026LFM3} & 2B & \multicolumn{2}{c|}{1.58} & \multicolumn{2}{c}{1.60} & \multicolumn{2}{c}{1.74} & \multicolumn{2}{c}{1.62} & \multicolumn{2}{c}{1.40} & \multicolumn{2}{c}{1.23} & \multicolumn{2}{c}{1.51} & \multicolumn{2}{c}{1.31} & \multicolumn{2}{c}{1.65} & \multicolumn{2}{c}{1.73} & \multicolumn{2}{c}{1.57} & \multicolumn{2}{c}{1.33} \\
\ind Gemma 4~\cite{team2026gemma} & E2B & \multicolumn{2}{c|}{1.28} & \multicolumn{2}{c}{1.30} & \multicolumn{2}{c}{1.36} & \multicolumn{2}{c}{1.28} & \multicolumn{2}{c}{0.99} & \multicolumn{2}{c}{\textbf{2.10}} & \multicolumn{2}{c}{1.18} & \multicolumn{2}{c}{1.44} & \multicolumn{2}{c}{1.45} & \multicolumn{2}{c}{1.14} & \multicolumn{2}{c}{1.12} & \multicolumn{2}{c}{0.92} \\
\ind Qwen3.5~\cite{qwen35} & 2B & \multicolumn{2}{c|}{1.74} & \multicolumn{2}{c}{1.75} & \multicolumn{2}{c}{2.01} & \multicolumn{2}{c}{1.76} & \multicolumn{2}{c}{1.44} & \multicolumn{2}{c}{1.32} & \multicolumn{2}{c}{1.72} & \multicolumn{2}{c}{1.71} & \multicolumn{2}{c}{1.97} & \multicolumn{2}{c}{1.92} & \multicolumn{2}{c}{1.77} & \multicolumn{2}{c}{1.42} \\
\ind Cosmos-R2~\cite{nvidia2025cosmosreason2} & 2B & \multicolumn{2}{c|}{1.57} & \multicolumn{2}{c}{1.61} & \multicolumn{2}{c}{1.81} & \multicolumn{2}{c}{1.65} & \multicolumn{2}{c}{1.27} & \multicolumn{2}{c}{1.08} & \multicolumn{2}{c}{1.44} & \multicolumn{2}{c}{1.14} & \multicolumn{2}{c}{1.72} & \multicolumn{2}{c}{1.47} & \multicolumn{2}{c}{1.38} & \multicolumn{2}{c}{1.34} \\
\ind Ministral 3~\cite{liu2026ministral} & 3B & \multicolumn{2}{c|}{1.57} & \multicolumn{2}{c}{1.54} & \multicolumn{2}{c}{1.66} & \multicolumn{2}{c}{1.58} & \multicolumn{2}{c}{1.28} & \multicolumn{2}{c}{1.21} & \multicolumn{2}{c}{1.57} & \multicolumn{2}{c}{1.70} & \multicolumn{2}{c}{1.76} & \multicolumn{2}{c}{1.69} & \multicolumn{2}{c}{1.60} & \multicolumn{2}{c}{1.29} \\
\ind InternVL3~\cite{zhu2026internvl3} & 2B & \multicolumn{2}{c|}{1.52} & \multicolumn{2}{c}{1.55} & \multicolumn{2}{c}{1.70} & \multicolumn{2}{c}{1.57} & \multicolumn{2}{c}{1.23} & \multicolumn{2}{c}{1.10} & \multicolumn{2}{c}{1.42} & \multicolumn{2}{c}{1.15} & \multicolumn{2}{c}{1.71} & \multicolumn{2}{c}{1.61} & \multicolumn{2}{c}{1.25} & \multicolumn{2}{c}{1.26} \\
\midrule
\textbf{Finetuned} & & & & & & & & & & & & & & & & & & & & & & & & & \\
\ind Qwen-Drive~\cite{zhou2026qwendrive} & 4B & 1.64 & {\scriptsize \textcolor{red}{$-$15\%}} & 1.65 & {\scriptsize \textcolor{red}{$-$14\%}} & 1.74 & {\scriptsize \textcolor{red}{$-$16\%}} & 1.71 & {\scriptsize \textcolor{red}{$-$12\%}} & 1.27 & {\scriptsize \textcolor{red}{$-$19\%}} & 1.31 & {\scriptsize \textcolor{red}{$-$9\%}} & 1.60 & {\scriptsize \textcolor{red}{$-$19\%}} & 1.42 & {\scriptsize \textcolor{red}{$-$32\%}} & 1.81 & {\scriptsize \textcolor{red}{$-$16\%}} & 1.84 & {\scriptsize \textcolor{red}{$-$15\%}} & 1.56 & {\scriptsize \textcolor{red}{$-$15\%}} & 1.39 & {\scriptsize \textcolor{red}{$-$17\%}} \\
\ind LFM3-VL~\cite{liquidAI2026LFM3} & 2B & 1.12 & {\scriptsize \textcolor{red}{$-$29\%}} & 1.12 & {\scriptsize \textcolor{red}{$-$30\%}} & 1.24 & {\scriptsize \textcolor{red}{$-$29\%}} & 1.16 & {\scriptsize \textcolor{red}{$-$29\%}} & 1.01 & {\scriptsize \textcolor{red}{$-$28\%}} & 0.55 & {\scriptsize \textcolor{red}{$-$55\%}} & 1.05 & {\scriptsize \textcolor{red}{$-$30\%}} & 0.82 & {\scriptsize \textcolor{red}{$-$37\%}} & 1.21 & {\scriptsize \textcolor{red}{$-$26\%}} & 1.54 & {\scriptsize \textcolor{red}{$-$11\%}} & 0.84 & {\scriptsize \textcolor{red}{$-$46\%}} & 0.83 & {\scriptsize \textcolor{red}{$-$37\%}} \\
\ind Gemma 4~\cite{team2026gemma} & E2B & 1.25 & {\scriptsize \textcolor{red}{$-$2\%}} & 1.28 & {\scriptsize \textcolor{red}{$-$2\%}} & 1.30 & {\scriptsize \textcolor{red}{$-$4\%}} & 1.33 & {\scriptsize \textcolor{teal}{+4\%}} & 0.99 & {\scriptsize 0\%} & 1.21 & {\scriptsize \textcolor{red}{$-$42\%}} & 1.17 & {\scriptsize \textcolor{red}{$-$1\%}} & 0.88 & {\scriptsize \textcolor{red}{$-$39\%}} & 1.35 & {\scriptsize \textcolor{red}{$-$7\%}} & 1.37 & {\scriptsize \textcolor{teal}{+21\%}} & 1.22 & {\scriptsize \textcolor{teal}{+9\%}} & 1.04 & {\scriptsize \textcolor{teal}{+13\%}} \\
\ind Qwen3.5~\cite{qwen35} & 2B & 1.34 & {\scriptsize \textcolor{red}{$-$23\%}} & 1.36 & {\scriptsize \textcolor{red}{$-$22\%}} & 1.45 & {\scriptsize \textcolor{red}{$-$28\%}} & 1.42 & {\scriptsize \textcolor{red}{$-$19\%}} & 1.04 & {\scriptsize \textcolor{red}{$-$27\%}} & 0.95 & {\scriptsize \textcolor{red}{$-$28\%}} & 1.24 & {\scriptsize \textcolor{red}{$-$28\%}} & 0.86 & {\scriptsize \textcolor{red}{$-$50\%}} & 1.42 & {\scriptsize \textcolor{red}{$-$28\%}} & 1.65 & {\scriptsize \textcolor{red}{$-$14\%}} & 1.10 & {\scriptsize \textcolor{red}{$-$38\%}} & 1.14 & {\scriptsize \textcolor{red}{$-$20\%}} \\
\ind Cosmos-R2~\cite{nvidia2025cosmosreason2} & 2B & 1.37 & {\scriptsize \textcolor{red}{$-$13\%}} & 1.39 & {\scriptsize \textcolor{red}{$-$14\%}} & 1.46 & {\scriptsize \textcolor{red}{$-$19\%}} & 1.45 & {\scriptsize \textcolor{red}{$-$12\%}} & 1.10 & {\scriptsize \textcolor{red}{$-$14\%}} & 0.95 & {\scriptsize \textcolor{red}{$-$12\%}} & 1.26 & {\scriptsize \textcolor{red}{$-$12\%}} & 0.93 & {\scriptsize \textcolor{red}{$-$19\%}} & 1.45 & {\scriptsize \textcolor{red}{$-$16\%}} & 1.62 & {\scriptsize \textcolor{teal}{+10\%}} & 1.26 & {\scriptsize \textcolor{red}{$-$9\%}} & 1.05 & {\scriptsize \textcolor{red}{$-$21\%}} \\
\ind Ministral 3~\cite{liu2026ministral} & 3B & 0.93 & {\scriptsize \textcolor{red}{$-$41\%}} & 0.90 & {\scriptsize \textcolor{red}{$-$42\%}} & 0.97 & {\scriptsize \textcolor{red}{$-$42\%}} & 0.92 & {\scriptsize \textcolor{red}{$-$42\%}} & 0.78 & {\scriptsize \textcolor{red}{$-$39\%}} & 0.61 & {\scriptsize \textcolor{red}{$-$49\%}} & 0.97 & {\scriptsize \textcolor{red}{$-$38\%}} & 0.73 & {\scriptsize \textcolor{red}{$-$57\%}} & 1.22 & {\scriptsize \textcolor{red}{$-$31\%}} & 1.30 & {\scriptsize \textcolor{red}{$-$23\%}} & 0.74 & {\scriptsize \textcolor{red}{$-$54\%}} & 0.82 & {\scriptsize \textcolor{red}{$-$37\%}} \\
\ind InternVL3~\cite{zhu2026internvl3} & 2B & 1.47 & {\scriptsize \textcolor{red}{$-$3\%}} & 1.52 & {\scriptsize \textcolor{red}{$-$2\%}} & 1.62 & {\scriptsize \textcolor{red}{$-$5\%}} & 1.58 & {\scriptsize 0\%} & 1.23 & {\scriptsize \textcolor{red}{$-$1\%}} & 1.02 & {\scriptsize \textcolor{red}{$-$7\%}} & 1.33 & {\scriptsize \textcolor{red}{$-$6\%}} & 0.89 & {\scriptsize \textcolor{red}{$-$22\%}} & 1.48 & {\scriptsize \textcolor{red}{$-$13\%}} & 1.76 & {\scriptsize \textcolor{teal}{+9\%}} & 1.25 & {\scriptsize 0\%} & 1.20 & {\scriptsize \textcolor{red}{$-$5\%}} \\
\bottomrule
\end{tabular}%
}
\vspace{1em}
}]

\section{Results on MMBench-Video}
\label{supp:mmbench}
To check how much finetuning on MEIGA affects the general behaviour of the small VLMs, we evaluate them on the full MMBench-Video benchmark~\cite{fang2024mmbench}: 609 videos (17--360\,s) and 1998 open-ended questions, asked independently and grouped into perception and reasoning categories. Inference follows the prompt format of our driving evaluation, with 32 timestamped frames at $448\times448$ for all models, greedy decoding and thinking disabled. Scoring follows VLMEvalKit with gpt-oss-20b as judge instead of GPT-4-turbo, so the scores (0--3) are only comparable among our models. \Cref{tab:mmbench-full} reports the score per category; the \textit{Avg.} columns average each capability, and \textit{Overall} averages all questions.
\paragraph{Perception.} Coarse perception (CP) covers global aspects of the video, such as its theme, emotion, scene and style. Fine-grained perception is split into single-instance (FP-S), covering individual elements such as text, objects, attributes, events, human motion and counts, and cross-instance (FP-C), covering spatial relations and interactions between elements. Hallucination (HL) measures whether the model avoids describing content absent from the video.
\paragraph{Reasoning.} Logic reasoning (LR) involves structured text and calculations, and attribute reasoning (AR) requires inferring the physical properties, function and identity of elements. Relation reasoning (RR) addresses natural, physical and social relations between elements, and commonsense reasoning (CSR) applies everyday knowledge to the video. Temporal reasoning (TR) comprises counterfactual, causal and predictive questions about its events.

\paragraph{Results.} Finetuning on MEIGA lowers the overall MMBench-Video score of every small VLM, but the extent varies widely across models. Ministral3-3B and LFM3-VL-2B lose a large part of their general video ability, whereas InternVL3-2B and Gemma4-E2B remain almost unchanged. The effect is not uniform across categories either. Logic reasoning is the most consistently affected category, dropping clearly for every model, while relation reasoning is the only category that improves for several of them. Among all models, InternVL3-2B best retains its general capabilities: apart from logic and attribute reasoning, its scores barely change after finetuning. Specializing a small VLM on driving under real degradations therefore does not necessarily come at the cost of its general video understanding, although this depends strongly on the base model.

\section{Dataset Statistics}
\label{supp:dataset}
\begin{figure}[t]
    \centering
    \includegraphics[width=0.8\linewidth]{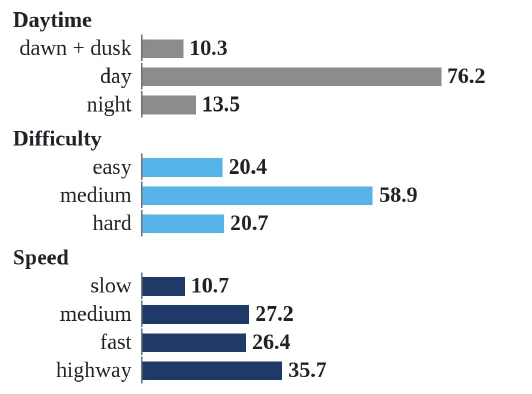}
    \caption{Distribution (\%) of the MEIGA clips by daytime, difficulty, and ego speed.}
    \label{fig:distributions}
\end{figure}

\Cref{fig:distributions} shows the distribution of the MEIGA clips by daytime, difficulty, and ego speed. Daytime and difficulty are computed as described in Section 3.2 from the main paper, and the speed groups follow the thresholds used to define the clip length: slow (0--22\,km/h), medium (22--58\,km/h), fast (58--95\,km/h), and highway (95--120\,km/h). As for the degradation parameters, typical values range from $\tau = 21$\,ms and $|EV| = 0.3$ for easy recordings to $\tau = 10$\,ms and $|EV| = 1.6$ for hard ones.

\section{Training Strategy and Hyperparameters}
\label{supp:hyperparams}
\label{subsec:strat}
All small VLMs are trained with the same recipe, adapted from the official InternVL3 implementation \citep{zhu2026internvl3,opengvlab2025internvl3} with minimal architecture-specific changes. Training proceeds in five stages over progressively larger subsets of the MEIGA training clips (100, 500, 1000, 2000, and all 3558 clips), with 5 epochs per stage. In the first four stages, we adopt a curriculum~\cite{bengio2009curriculum} based on the difficulty of the degraded clips (Sec. 3.2), so that the model adapts to the driving domain under mild degradations before facing severe ones. The curriculum is dynamic: clips are drawn so that the share of each difficulty level changes gradually at every epoch, from mostly easy clips ($\approx$60\% easy, 35\% medium, 5\% hard) in the first epoch to harder ones ($\approx$5\% easy, 67\% medium, 28\% hard) in the last epoch of the fourth stage. These endpoints are chosen so that, weighted by stage size, each difficulty level matches its proportion in the training set; the final stage uses all clips without a curriculum.

Every selected clip is used twice per epoch, once in its clean version and once in a degraded version, supervised with the first and second annotation rounds (Section 3.3 of the main paper), respectively. The degraded version is drawn with equal probability from the real and synthetic degradations and redrawn every epoch. Both the curriculum and data composition are ablated in Section 5 of the main paper.

Training uses the standard autoregressive cross-entropy loss on the answer tokens, with LoRA adapters (rank 16, $\alpha = 32$, dropout 0.05) on both the language model and the vision encoder, using AdamW (learning rate $10^{-4}$, weight decay 0.05), an effective batch size of 16 clips, and bf16 precision. Within each stage, the learning rate follows a warmup-stable-decay schedule: a linear warmup over 20 steps, a constant phase, and a cosine decay over the last 20\% of the stage to $0.1\times$ the peak learning rate, so that every stage ends with an annealed checkpoint that initializes the next one. Random JPEG compression and Gaussian noise are applied to the frames during training.

\section{Selection of Prompts}
\label{subsec:prompts}

During the development of the datasets and the evaluation performed on the results, the prompts selected for the different MLLMs have defined the whole study. In the case of the labelling of the questions and the answers provided by each MLLM, the prompts were adapted to a driving environment as it is the dataset used. The prompt used for answering was 

\begin{highlightquestion}
\ttfamily\scriptsize
This driving clip lasts \{T\} seconds. The following \{N\} frames are given in chronological order, at these timestamps in seconds from the start of the clip: \{t\_1\}, \dots{}, \{t\_N\}.\\
{[}frame 1{]} \dots{} {[}frame N{]}\\[0.5em]
Answer the following \{n\} questions about THIS clip, based only on what is visible in the frames. Express every time reference in seconds within [0.00, \{T\}].\\[0.5em]
1. \{question\_1\}\\
\dots{}\\
n. \{question\_n\}\\[0.5em]
Respond with ONLY a JSON object of this exact form, with exactly \{n\} strings in the SAME order as the questions:\\
\{\char34 answers\char34: [\char34...\char34, \char34...\char34]\}
\end{highlightquestion}

For degraded clips, the large-VLM and baseline small VLM prompt differs slightly from the clean one; this difference does not affect the results, as using the same prompt would yield very similar results.

The prompts used to gather the questions by Qwen are collected at \Cref{tab:qwen-prompt}. This prompt needed to represent the 10 different tasks that were evaluated through this study, such as traffic sign identification or temporal grounding.

Finally, the prompt used by the gpt-oss judge was also required to be defined. The goal of the prompt was to align the score from the gpt-oss to the human ground-truth evaluation performed at Table 1 from the main paper. At \Cref{tab:judge-prompt} a summary of the key elements of each task prompt are collected, which were decided by the two expert human annotators.

\section{Full Results of Evaluation Metrics}
\label{supp:eval_metrics}
We evaluate different LLM-based metrics to check the performance of the VLMs on our dataset. As shown in Section 3.4 of the main paper, the metric that was most aligned with the ground-truths human-supervised metric was the gpt-oss-20b judge. Based on that we decided to only use that metric for our results. In \Cref{tab:vlms-metrics}, the results achieved for each metric are further represented. BLEU and METEOR, as they are sensitive to word ordering are the worst aligned with our human evaluations. SigLIP, as it gets the input images to decide its score, and it is not trained on that set, it does not perform correctly either. The same happens to BERTScore, which Table 2 from the main paper already showed that it did not align correctly, probably due to not being trained on similar data. Finally, we inspect the behaviour of an LLM trained to be a judge, such as Prometheus-2, which clearly is not as aligned as the gpt-oss-20b judge reported. These results justify the use of gpt-oss-20b judge as the only metric for this dataset evaluation.

\begin{table*}[t]
\centering
\caption{Prompt used to generate the annotations with Qwen. The model receives the clip frames with their timestamps and is asked to first analyse the scene and then output a JSON object with a caption, a dense caption and 5--9 question--answer pairs chosen from the task catalog above, following the reference templates.}
\footnotesize
\renewcommand{\arraystretch}{1.15}
\rowcolors{2}{white}{gray!12}
\begin{tabular}{l p{0.42\textwidth} p{0.36\textwidth}}
\hline
\textbf{Task} & \textbf{Instruction given to the model} & \textbf{Reference template} \\
\hline
caption & 1--2 sentences, global description with no temporal references. & \textit{Describe the driving scene shown in the clip.} \\
dense\_caption & 3--6 sentences in temporal order, with at least 2 explicit time references. & \textit{Narrate the events of the clip from beginning to end, indicating when each one occurs.} \\
counting & Count clearly visible objects/agents; only if the count is unambiguous (otherwise ``at least N''). & \textit{How many \{object\} can be seen in \{area\}?} \\
existence & Presence or absence of something; the answer starts with Yes/No and a brief detail. & \textit{Does any \{object\} appear in the scene?} \\
attribute & Color, type or state of one specific, clearly identifiable object. & \textit{What color is \{object\}?} \\
spatial & Relative position between two elements, or left/right with respect to the direction of travel. & \textit{Is \{object\} on the left or the right side of the road?} \\
motion\_direction & Direction of movement of an agent other than the ego vehicle. & \textit{Is \{agent\} approaching or moving away from the recording vehicle?} \\
hazards & Risk situations and when they occur; if none, the answer states that no hazards are apparent. & \textit{Is there any potential hazard in this scene? Describe it.} \\
ego\_action & What the recording vehicle does (going straight, turning, braking, \dots), in temporal order. & \textit{What does the recording vehicle do during the clip?} \\
temporal\_grounding & When an event happens, in seconds or as an interval, using the frame timestamps. & \textit{Between which seconds does \{event\}?} \\
event\_order & Which of two events happens first; only if the clip contains two clearly separated events. & \textit{What happens first: \{event\_a\} or \{event\_b\}?} \\
traffic\_signs & What a traffic sign indicates; only if it is clearly legible. & \textit{What does the traffic sign seen in \{area\} indicate?} \\
\hline
\end{tabular}
\label{tab:qwen-prompt}
\end{table*}

\begin{table*}[t]
\centering
\caption{Summary of the per-task rubric given to the LLM judges. The judge compares each answer with is corresponding Ground Truth and assigns a score from 1 to 5 following the rubric; an answer is considered correct when its score is 4 or higher.}
\footnotesize
\renewcommand{\arraystretch}{1.15}
\rowcolors{2}{white}{gray!12}
\begin{tabular}{l p{0.25\textwidth} p{0.28\textwidth} p{0.28\textwidth}}
\hline
\textbf{Task} & \textbf{What is compared} & \textbf{Correct (score $\geq$ 4)} & \textbf{Incorrect (score $\leq$ 3)} \\
\hline
counting & The count against the reference number or range. & Exact count or a value inside the reference range; also the correct count stated with hedging (``at least N''). & Off by one or more, or no usable count. \\
existence & Only the yes/no conclusion about the element. & Same yes/no conclusion as the reference, even if hedged. & Opposite or leaning-opposite conclusion, or no clear yes/no. \\
attribute & The attribute (usually a color) of the object asked about. & Same attribute; shades and spellings of the same color, or one of the object's colors, are accepted. & A different color or type (e.g.\ orange vs.\ red, silver vs.\ grey), mixing it with a wrong one, too vague, or ``not visible''. \\
spatial & The position of the object (left, right, both sides, center). & Same position as the reference, even if hedged. & Wrong or opposite side, only one side when the reference says both, or ambiguous. \\
motion\_direction & The motion of the agent (approaching vs.\ moving away, moving vs.\ stationary, \dots). & Same motion as the reference, even if hedged. & Opposite or different motion, or ambiguous. \\
event\_order & Which event or object happens first. & Same event/object as the reference, regardless of wording. & A different event, or mentions both without committing. \\
temporal\_grounding & The time of the event: its moment and the width of the interval. & Right moment (within about one second) and not much wider than the reference. & Off by about two seconds or more, or an interval covering a large part of the clip. \\
ego\_action & The key maneuvers of the ego vehicle (lane change, turn, overtaking, stopping, starting). & The main maneuver of the reference, with no invented maneuver or wrong lane; missing non-key details (gentle curves, slowing down) is fine. & A different or invented maneuver, wrong lane, only ``drives forward'' when the reference has a key maneuver, or too vague. \\
hazards & Whether there is a potential hazard and, if so, which one. & Same conclusion; if a hazard is named, the same one. Mild cautions about elements the reference mentions are fine. & Opposite conclusion (e.g.\ inventing a hazard), a clearly different hazard, or no commitment. \\
traffic\_signs & The meaning or content of the sign. & Same meaning (paraphrase or translation allowed); extra non-contradicting information or missing secondary details (units, distances) are fine. & A different sign, wrong number or direction, ``not legible'', a bare number without meaning, or only part of the required items. \\
\hline
\end{tabular}
\label{tab:judge-prompt}
\end{table*}

\clearpage

\begin{table*}[t]
\centering
\caption{Score of each VLM per task under every evaluation metric, computed between each VLM's answer and our human ground truth (100 questions per task, clean clips). Each row block compares two metrics of the same family: lexical overlap (BLEU, METEOR), embedding similarity (SigLIP, BERTScore) and LLM-as-a-judge (Prometheus-2-7B, gpt-oss-20b; mean score from 1 to 5). Best model per task and metric, excluding Qwen3.5 (the annotator), in bold.}
\label{tab:vlms-metrics}
\scriptsize
\setlength{\tabcolsep}{3pt}
\newcommand{\rotmodel}[1]{\makebox[0pt][l]{\rotatebox{45}{#1}}}
\begin{tabular*}{0.96\textwidth}{@{\extracolsep{\fill}}l*{9}{c}@{\hspace{10pt}}*{9}{c}@{}}
\toprule
Task & \rotmodel{Qwen3.5} & \rotmodel{Gemma 4} & \rotmodel{Llama 4} & \rotmodel{Mistral} & \rotmodel{DeepSeek} & \rotmodel{Nemotron} & \rotmodel{Cosmos 3} & \rotmodel{Kimi K3} & \rotmodel{Step} & \rotmodel{Qwen3.5} & \rotmodel{Gemma 4} & \rotmodel{Llama 4} & \rotmodel{Mistral} & \rotmodel{DeepSeek} & \rotmodel{Nemotron} & \rotmodel{Cosmos 3} & \rotmodel{Kimi K3} & \rotmodel{Step} \\
\midrule
& \multicolumn{9}{c}{\textbf{BLEU}} & \multicolumn{9}{c}{\textbf{METEOR}} \\
\cmidrule(lr){2-10}\cmidrule(l){11-19}
Counting & 0.003 & 0.098 & 0.076 & 0.059 & 0.082 & 0.075 & \textbf{0.105} & 0.102 & 0.096 & 0.205 & 0.291 & 0.220 & 0.215 & 0.279 & 0.223 & 0.300 & \textbf{0.305} & 0.273 \\
Existence & 0.022 & 0.106 & 0.118 & 0.117 & 0.132 & 0.132 & 0.101 & 0.114 & \textbf{0.143} & 0.250 & 0.376 & 0.378 & 0.388 & \textbf{0.414} & 0.405 & 0.371 & 0.376 & 0.409 \\
Attribute & 0.277 & \textbf{0.116} & 0.071 & 0.097 & 0.061 & 0.060 & 0.036 & 0.047 & 0.028 & 0.527 & \textbf{0.284} & 0.209 & 0.237 & 0.185 & 0.178 & 0.147 & 0.157 & 0.144 \\
Spatial & 0.212 & 0.190 & 0.177 & 0.164 & \textbf{0.210} & 0.143 & 0.159 & 0.164 & 0.190 & 0.591 & \textbf{0.488} & 0.444 & 0.449 & 0.484 & 0.366 & 0.468 & 0.422 & 0.395 \\
Motion dir. & 0.121 & 0.120 & \textbf{0.122} & 0.108 & 0.109 & 0.101 & 0.117 & 0.114 & 0.101 & 0.545 & 0.419 & 0.380 & 0.365 & 0.351 & 0.340 & \textbf{0.423} & 0.359 & 0.342 \\
Event order & 0.302 & 0.486 & 0.398 & 0.470 & 0.525 & 0.466 & \textbf{0.584} & 0.369 & 0.379 & 0.743 & \textbf{0.801} & 0.642 & 0.722 & 0.740 & 0.717 & 0.773 & 0.691 & 0.709 \\
Temporal gr. & 0.032 & 0.044 & 0.018 & 0.021 & \textbf{0.047} & 0.032 & 0.035 & 0.045 & 0.024 & 0.210 & \textbf{0.232} & 0.058 & 0.077 & 0.221 & 0.127 & 0.104 & \textbf{0.232} & 0.059 \\
Ego action & 0.075 & 0.044 & 0.039 & \textbf{0.051} & 0.037 & 0.033 & 0.049 & 0.038 & 0.039 & 0.347 & 0.263 & 0.212 & 0.249 & 0.242 & 0.202 & \textbf{0.372} & 0.338 & 0.326 \\
Hazards & 0.025 & 0.072 & 0.051 & 0.089 & 0.085 & \textbf{0.096} & 0.063 & 0.019 & 0.065 & 0.234 & 0.308 & 0.231 & \textbf{0.341} & 0.312 & 0.300 & 0.259 & 0.180 & 0.214 \\
Traffic signs & 0.066 & 0.105 & 0.062 & 0.120 & \textbf{0.131} & 0.115 & 0.060 & 0.074 & 0.102 & 0.381 & 0.427 & 0.242 & 0.369 & \textbf{0.446} & 0.341 & 0.353 & 0.404 & 0.369 \\
\cmidrule(lr){2-10}\cmidrule(l){11-19}
\textit{Mean} & 0.113 & 0.138 & 0.113 & 0.130 & \textbf{0.142} & 0.125 & 0.131 & 0.109 & 0.117 & 0.403 & \textbf{0.389} & 0.302 & 0.341 & 0.367 & 0.320 & 0.357 & 0.346 & 0.324 \\
\midrule
& \multicolumn{9}{c}{\textbf{SigLIP (cosine)}} & \multicolumn{9}{c}{\textbf{BERTScore (F1)}} \\
\cmidrule(lr){2-10}\cmidrule(l){11-19}
Counting & 0.605 & 0.907 & 0.910 & 0.890 & 0.911 & 0.924 & \textbf{0.946} & 0.915 & \textbf{0.946} & 0.838 & 0.959 & 0.958 & 0.952 & 0.962 & 0.965 & 0.974 & 0.964 & \textbf{0.975} \\
Existence & 0.724 & 0.870 & 0.905 & 0.897 & 0.924 & 0.932 & 0.858 & 0.880 & \textbf{0.951} & 0.864 & 0.914 & 0.940 & 0.942 & 0.960 & 0.951 & 0.918 & 0.935 & \textbf{0.975} \\
Attribute & 0.853 & \textbf{0.765} & 0.724 & 0.746 & 0.724 & 0.720 & 0.708 & 0.708 & 0.699 & 0.923 & \textbf{0.888} & 0.874 & 0.878 & 0.874 & 0.872 & 0.869 & 0.869 & 0.868 \\
Spatial & 0.743 & 0.783 & 0.797 & 0.809 & \textbf{0.833} & 0.820 & 0.753 & 0.800 & 0.810 & 0.891 & 0.908 & 0.906 & 0.901 & 0.908 & 0.904 & 0.900 & 0.902 & \textbf{0.909} \\
Motion dir. & 0.728 & 0.843 & 0.867 & 0.844 & 0.868 & 0.870 & 0.816 & 0.863 & \textbf{0.872} & 0.875 & 0.904 & \textbf{0.909} & 0.896 & 0.898 & 0.901 & 0.902 & 0.906 & \textbf{0.909} \\
Event order & 0.869 & 0.914 & 0.876 & 0.906 & 0.912 & 0.902 & \textbf{0.935} & 0.876 & 0.869 & 0.917 & 0.940 & 0.929 & 0.937 & 0.940 & 0.937 & \textbf{0.953} & 0.921 & 0.934 \\
Temporal gr. & 0.658 & 0.701 & 0.673 & 0.671 & \textbf{0.773} & 0.728 & 0.709 & 0.745 & 0.706 & 0.877 & 0.898 & 0.869 & 0.873 & \textbf{0.911} & 0.891 & 0.887 & 0.908 & 0.886 \\
Ego action & 0.827 & 0.785 & 0.785 & 0.793 & \textbf{0.808} & \textbf{0.808} & 0.726 & 0.793 & 0.785 & 0.899 & 0.885 & 0.877 & \textbf{0.886} & 0.882 & 0.882 & 0.885 & 0.884 & 0.881 \\
Hazards & 0.742 & 0.793 & 0.763 & 0.839 & 0.835 & \textbf{0.852} & 0.759 & 0.690 & 0.813 & 0.866 & 0.889 & 0.878 & 0.918 & 0.913 & \textbf{0.925} & 0.863 & 0.836 & 0.906 \\
Traffic signs & 0.801 & 0.795 & 0.779 & 0.790 & \textbf{0.838} & 0.826 & 0.739 & 0.777 & 0.788 & 0.894 & 0.902 & 0.883 & 0.896 & \textbf{0.906} & 0.901 & 0.888 & 0.887 & 0.892 \\
\cmidrule(lr){2-10}\cmidrule(l){11-19}
\textit{Mean} & 0.755 & 0.816 & 0.808 & 0.818 & \textbf{0.843} & 0.838 & 0.795 & 0.805 & 0.824 & 0.884 & 0.909 & 0.902 & 0.908 & \textbf{0.915} & 0.913 & 0.904 & 0.901 & 0.914 \\
\midrule
& \multicolumn{9}{c}{\textbf{Prometheus-2-7B judge (1--5)}} & \multicolumn{9}{c}{\textbf{gpt-oss-20b judge (1--5)}} \\
\cmidrule(lr){2-10}\cmidrule(l){11-19}
Counting & 4.51 & 3.80 & 3.26 & 3.40 & 3.67 & 3.26 & 3.81 & \textbf{3.89} & 3.65 & 4.06 & 4.11 & 3.70 & 3.75 & 4.00 & 3.66 & 4.10 & \textbf{4.12} & 3.99 \\
Existence & 4.88 & 4.68 & 4.72 & 4.80 & 4.79 & 4.76 & 4.84 & \textbf{4.86} & 4.62 & 4.76 & 4.64 & 4.36 & 4.64 & \textbf{4.72} & 4.52 & 4.68 & \textbf{4.72} & 4.52 \\
Attribute & 4.61 & 4.70 & 4.54 & 4.69 & 4.71 & 4.53 & 4.54 & 4.67 & \textbf{4.78} & 4.70 & 4.70 & 4.42 & 4.70 & 4.72 & 4.52 & 4.50 & 4.60 & \textbf{4.80} \\
Spatial & 4.60 & 4.17 & 4.01 & 4.00 & 4.25 & 3.95 & \textbf{4.30} & 4.17 & 4.06 & 4.79 & 4.72 & 4.66 & 4.56 & 4.81 & 4.72 & 4.72 & \textbf{4.85} & 4.82 \\
Motion dir. & 4.53 & 4.10 & 4.10 & 3.88 & 4.10 & 4.25 & 4.24 & \textbf{4.63} & 4.20 & 4.29 & 4.01 & 4.05 & 3.72 & 3.99 & 4.09 & 4.20 & \textbf{4.47} & 4.01 \\
Event order & 4.85 & 4.62 & 3.74 & 3.93 & 4.19 & 4.18 & 4.39 & \textbf{4.68} & 3.67 & 4.80 & 4.64 & 3.78 & 4.04 & 4.24 & 4.28 & 4.56 & \textbf{4.72} & 4.01 \\
Temporal gr. & 2.69 & 1.55 & 1.79 & 1.82 & 1.82 & 1.47 & 1.81 & \textbf{2.22} & 1.24 & 3.48 & 3.36 & 2.21 & 2.67 & 3.40 & 2.53 & 3.62 & \textbf{3.86} & 2.66 \\
Ego action & 4.48 & 3.71 & 3.01 & 3.00 & 3.76 & 2.73 & \textbf{4.71} & \textbf{4.71} & 3.67 & 4.12 & 4.06 & 3.43 & 3.78 & 4.13 & 3.79 & \textbf{4.22} & 4.12 & 3.97 \\
Hazards & 4.30 & 4.60 & 3.89 & 4.33 & 4.36 & 3.91 & 4.51 & \textbf{4.76} & 3.76 & 4.73 & 4.50 & 3.63 & \textbf{4.68} & 4.23 & 4.07 & 4.47 & 3.71 & 3.06 \\
Traffic signs & 4.06 & 4.21 & 3.90 & 4.05 & 4.28 & 3.87 & 3.83 & \textbf{4.37} & 4.20 & 4.46 & 3.91 & 2.96 & 3.48 & 4.06 & 3.69 & 4.03 & \textbf{4.19} & 3.99 \\
\cmidrule(lr){2-10}\cmidrule(l){11-19}
\textit{Mean} & 4.35 & 4.01 & 3.70 & 3.79 & 3.99 & 3.69 & 4.10 & \textbf{4.30} & 3.79 & 4.42 & 4.26 & 3.72 & 4.00 & 4.23 & 3.99 & 4.31 & \textbf{4.34} & 3.98 \\
\bottomrule
\end{tabular*}
\end{table*}

\end{document}